# Ossa: A compact vision-language model trained on 2.36 million question-answer pairs for musculoskeletal radiograph interpretation

Jihun Kim[1,2,*], Dong Hyun Kim[3,4,*], Youngmin Kim[1], Geonhee Lee[1,5], Chungmu Jun[6], Chang Won Park[6], Youmin Shin[1,7], Jiho Song[8], Soomin Kim[8], Seowoo Lee[9], Hong-In Kim[10], Du Hyun Ro[11,12,†], Young-Gon Kim[13,14,†]

[1]Department of Transdisciplinary Medicine, Seoul National University Hospital, Seoul, Republic of Korea

[2]Department of Applied Bioengineering, Graduate School of Convergence Science and Technology, Seoul National University, Suwon, Republic of Korea

[3]Department of Radiology, SMG-SNU Boramae Medical Center, Seoul, Republic of Korea

[4]College of Medicine, Seoul National University, Seoul, Republic of Korea

[5]Interdisciplinary Program of Medical Informatics, Seoul National University College of Medicine, Seoul, Republic of Korea

[6]Department of Orthopaedic Surgery, Seoul National University Hospital, Seoul, Republic of Korea

[7]Seoul AI School, Seoul School of Integrated Sciences and Technologies University, Seoul, Republic of Korea

[8]Department of Medicine, Seoul National University College of Medicine, Seoul, Republic of Korea

[9]Department of Radiology, Seoul National University College of Medicine, Seoul National University Hospital, Seoul, Republic of Korea

[10]NAVER, Seongnam, Republic of Korea

[11]Department of Orthopaedic Surgery, Healthcare AI Research Institute, Seoul National University Hospital, Seoul National University College of Medicine, Seoul, Republic of Korea

[12]CONNECTEVE Co., Ltd., Seoul, Republic of Korea

[13]Department of Transdisciplinary Medicine, Seoul National University Hospital, and Department of Medicine, Seoul National University College of Medicine, Seoul, Republic of Korea

[14]Healthcare AI Research Institute, Seoul National University Hospital, Seoul, Republic of Korea

*These authors contributed equally.

**Co-corresponding authors**

†Du Hyun Ro, M.D., Ph.D.

Clinical Associate Professor, Department of Orthopaedic Surgery

Director, Technology Research Center, Healthcare AI Research Institute

Seoul National University Hospital

#101, Daehak-ro, Jongno-gu, Seoul, 03080, Republic of Korea.

E-mail: duhyunro@gmail.com

†Young-Gon Kim, Ph.D.

Associate Professor, Department of Transdisciplinary Medicine

Seoul National University Hospital

#101, Daehak-ro, Jongno-gu, Seoul, 03080, Republic of Korea.

E-mail: younggon2.kim@gmail.com

# ABSTRACT

Most artificial intelligence systems for musculoskeletal radiographs address one region and one finding, and the field lacks the large image-report and question-answer collections that underpin chest radiograph vision-language models (VLMs). Here we show that a compact VLM fine-tuned on curated multisource data can interpret musculoskeletal radiographs across body regions and tasks. We converted hospital reports, public labels, literature figures and CT projections into 2.36 million question-answer pairs and fine-tuned Ossa, a 4-billion-parameter VLM for nine body regions. Across standardized evaluations against 24 open VLMs (2–321 billion parameters), Ossa had the highest internal AUROC on all ten appendicular findings (mean 0.883 versus 0.759), the highest mean spine AUROC (0.768 versus 0.714; ten open VLMs compared), the highest AUROC on most external test sets, and the best knee osteoarthritis grading and hip-fracture localization. Six readers evaluated 100 of its reports, rating them clinically acceptable in 72.5% of assessments (69.5–74.0% by reader group). After prospective validation, Ossa could support the initial interpretation of musculoskeletal radiographs on site, keeping patient data within the institution.

# INTRODUCTION

Radiographs remain the first-line examination for trauma, arthritis, bone tumors and postoperative follow-up, and they are often read first by emergency or orthopedic physicians before a radiologist reports them[1]. Errors at this stage matter: missed fractures accounted for about 80% of diagnostic errors in an emergency department[2], and emergency physicians initially missed 1.1% of 25,957 fractures in a more recent series[1]. In clinical practice, a single musculoskeletal (MSK) radiograph may show several findings, each of which must be identified and localized.

Most artificial intelligence (AI) systems for MSK radiographs focus on a single anatomical region or finding. Task-specific models detect fractures[3,4], classify hip fractures[5], grade knee osteoarthritis[6,7] or measure lower-limb alignment[8]; each covers one region or finding, is validated separately and needs further development before it can cover others. Public MSK radiograph datasets follow the same pattern, labeling images for one task such as abnormality[9], fracture[10], knee osteoarthritis grade[11] or spine lesions[12]. Chest radiography, by contrast, has public collections that pair hundreds of thousands of radiographs with reports[13,14] and large instruction and question-answer sets such as CheXinstruct[15] and ReXVQA[16], on which vision-language models (VLMs) have been trained and compared. MSK radiography has no comparable resource; available sets are a bone and joint benchmark that mixes multiple-choice and open-ended questions across radiographs, CT and MRI[17] and question-answer pairs derived from CT and MRI[18]. Such a training set is also harder to assemble than one for the chest: relevant findings differ between body regions, labels range from normal versus abnormal to fracture subtypes and bounding boxes, several views may share one report, and a visit-level report may describe several regions examined that day.

A single VLM could answer clinical questions, localize findings and generate radiology reports across multiple anatomical regions. VLMs have been developed for chest radiograph reporting[19–21], and generalist medical VLMs answer free-form questions and write reports across modalities[22–24]. Existing MSK models are either built around image encoders or limited in scope: SpineAgent is a multi-agent system for spine MRI report generation, built on a multi-sequence foundation model trained on 453,683 MRI series[25]; SKELEX learned a self-supervised radiograph encoder from more than 1.2 million radiographs and was fine-tuned per task[26]; SmartX, a multi-anatomy radiograph encoder trained on paired reports, uses task-specific heads for examination-level classification and a separate language model for report generation, which was evaluated only on chest radiographs[27]; and MSK-LLaVA, trained on radiographs of a single institution and tested externally at another hospital, generates reports from up to eight appendicular radiographs, without the spine, with public datasets assessed only through its image encoder[28]. MSK-CRAFT evaluates tool-using agents for structured MSK assessment, but accuracy remains limited even with specialist tools, particularly for case-level synthesis[29]. A general MSK model must also handle projections that change with the body region, findings that are small relative to the image, such as non-displaced fractures, and examinations that have to be read across several views.

Institutional data-sharing policies may restrict the transfer of radiographs and reports to external services[30]. Proprietary models may change over time, limiting reproducibility and retrospective auditing[31], while the largest open models require multi-GPU servers. A small model adapted to MSK data and run on the hospital’s own servers would avoid these barriers, but small multimodal models have generally trailed much larger ones, a gap that domain-specific training has narrowed for chest radiographs[20]. It is not known how well current open VLMs read MSK radiographs, whether one small model fine-tuned on institutional and public MSK data can exceed them across regions and findings, which training data drive any gains, and whether these gains, including localization, hold outside the training sources.

In this study, we converted institutional radiographs and reports, public dataset labels, literature figures and CT projections into 2.36 million curated question-answer pairs and developed Ossa by supervised fine-tuning of a general-purpose 4-billion-parameter VLM for eight appendicular regions and the spine. To our knowledge, Ossa is the first vision-language model to unify diverse musculoskeletal radiograph interpretation tasks across body regions in a single model. We addressed three questions. First, can a compact model adapted to MSK data outperform much larger open general and medical VLMs used as released? We compared Ossa with twenty-four open VLMs of 2 to 321 billion parameters and repeated the training recipe with a 9-billion-parameter base model and with longer training. Second, which data contribute to these gains? We retrained the model after removing individual data sources or question types. Third, do the gains extend beyond the training sources and beyond discrimination? We evaluated internal and external test sets, assessed fracture localization, knee osteoarthritis grading and report generation, and asked six readers whether the generated reports were clinically acceptable for a supervised first-pass role.

Ossa outperformed larger open VLMs across most evaluation settings (Fig. 1). In our experiments, removing institutional or public training data reduced performance on the corresponding test sets, whereas a larger base model or longer training yielded no consistent gains. Localization performance varied across datasets and findings, and 27.5% of reader gradings identified a clinically significant discrepancy or an unusable report.

# RESULTS

## Overview of Ossa and its evaluation

Ossa was trained on 2,359,357 question-answer pairs on 1.18 million images from six kinds of source: radiographs and reports of Seoul National University Hospital (SNUH; 65.2% of pairs), the training half of a hip fracture cohort from Seoul National University Bundang Hospital (SNUBH), public datasets, textbooks, literature figures and case collections, radiographs projected from CT, and text-only knowledge questions (Fig. 2; Appendix Table A3). The pairs covered yes/no questions on ten appendicular and ten spine findings, multiple-choice grading, localization boxes, reports and reasoning traces. Ossa is Qwen3.5-4B[32] fine-tuned with low-rank adaptation[33], with the last eight vision blocks and the vision-language projector also trained (Fig. 3; Methods). Internal test sets were SNUH radiographs from 2024 (eight appendicular regions, 3,846 cases of 3,502 patients; spine, 2,000 cases of 1,818 patients), from which patients in the training data were excluded, the test half of the SNUBH cohort and the official VinDr-SpineXR test split; external test sets came from Chung-Ang University Hospital (CAUH), SMG-SNU Boramae Medical Center, FracAtlas, MURA and a knee osteoarthritis dataset, none of which was used in training.

We compared Ossa with twenty-four open general and medical VLMs of up to 321B parameters, all used zero-shot (Table 1); Fig. 1 summarizes the comparison across tasks. Every model received the same images, question wording and scoring; for report generation, the comparators received a standard report instruction and Ossa the instruction used in its training (Table 5 caption; Appendix Table A1). Results are reported for internal (•) and external (▲) test sets.

## Discrimination

### *Internal test sets*

On the SNUH internal test set, Ossa had the highest AUROC on all ten findings, including the seven with at least 100 positives: fracture 0.925 versus 0.461–0.767 for the open models, degeneration 0.926 versus 0.479–0.768, bone lesion 0.926 versus 0.502–0.804, osteopenia 0.843 versus 0.496–0.724, calcification 0.829 versus 0.397–0.710, hardware 0.958 versus 0.592–0.932 and malalignment 0.819 versus 0.271–0.730. Relative to its base model (Qwen3.5-4B, mean AUROC 0.704), fine-tuning increased the mean AUROC across the ten findings by 0.179, to 0.883, without changing the backbone architecture. Against the best open model (GLM-5.3-Flash, 0.759), the difference in mean AUROC was +0.124 (95% CI +0.107 to +0.140; patient-level bootstrap). All differences from the best open model per finding were significant after Holm correction across 240 comparisons, except for the three findings with the fewest positives: effusion (58 positives), subluxation (37) and dislocation (21). For the ninth region, the spine (1,818 patients of the internal test set, 2,000 cases), Ossa’s mean AUROC over ten spine findings was 0.768 (0.770 averaged over three training seeds), against 0.714 for the best of ten open models given the same questions (GLM-5.3-Flash; difference of the seed mean +0.056, 95% CI +0.039 to +0.072) (Appendix Table A4). Across three training seeds the SNUH mean AUROC was $0.881 \pm 0.002$. Because finding prevalence differs between body regions, pooled discrimination may partly reflect recognition of the imaged region. Within each region, Ossa had a higher AUROC than its base model and GLM-5.3-Flash, the open comparator with the highest mean AUROC, in all 46 region-finding cells with at least ten positives and ten negatives; the 95% CIs of the differences excluded zero in 42 and 41 cells, respectively (unadjusted for multiplicity). Within-region AUROC was lower than pooled AUROC for some findings, most for effusion (0.75 versus 0.92; Fig. 4).

### ***Internal test sets from other sources***

On the test half of the SNUBH hip cohort and the official test split of VinDr-SpineXR, whose remaining data were used in training, Ossa had the highest AUROC on every finding; with Holm correction, the gains were significant for SNUBH hip fracture, spine osteophytes and disc narrowing, but not for vertebral collapse or listhesis.

### ***External test sets***

On the datasets and hospitals never used in training (▲ in Table 2), Ossa had the highest AUROC on most findings; the exception in Table 2 was MURA abnormality, where five open models were higher (0.795–0.808 versus 0.794). Two findings not listed in Table 2 were also exceptions: FracAtlas hardware, where nearly all models were at ceiling (AUROC $\geq 0.997$), and Boramae hardware (Fig. 5c). With Holm correction, the gains were significant for fracture in the box and fracture type at CAUH and for knee osteoarthritis, but not for fracture displacement at CAUH or for fracture and any abnormality on the Boramae expert set. On FracAtlas fracture Ossa reached 0.852 against 0.840 for MedGemma-1.5-4B (difference +0.013, 95% CI −0.009 to +0.035), and on MURA it was slightly lower than its base model (0.794 versus 0.801). The CAUH questions are box-prompted classification, not unprompted detection.

### *Prevalence*

Fig. 6 recomputes PPV at 90% specificity and AUPRC for prevalences of 1–50%. At each finding’s observed prevalence, the AUPRC of Ossa was 0.448 on the SNUH internal test set, against 0.282 for the best open model (GLM-5.3-Flash), 0.665 against 0.602 (MedGemma-1.5-4B) for FracAtlas fracture and 0.721 against 0.657 (GLM-5.3-Flash) on the Boramae expert set; PPV at 90% specificity was 0.334, 0.565 and 0.523, against 0.262, 0.522 (MedGemma-1.5-4B) and 0.498. Margins narrowed at low prevalence: at 1%, PPV differed by at most 0.022, and on FracAtlas GLM-5.3-Flash had a slightly higher AUPRC than Ossa at 1% prevalence (0.240 versus 0.235).

## Localization, laterality and reports

### *Fracture and lesion grounding*

Ossa was asked for the box of a finding on positive radiographs, and its first box was compared with the reference boxes of the CAUH readers, FracAtlas and the VinDr-SpineXR test split (Table 3). An answer without a valid box counted as a failure; Ossa returned a box for every positive CAUH and FracAtlas radiograph. On CAUH hip radiographs, the center of this box lay inside a reference box in 89.9% (95% CI 86.5 to 93.0) and the box reached an intersection over union (IoU) of at least 0.5 in 41.6%, against 67.3% and 24.5% for the best open models and 31.5% and 2.8% for the base model. On FracAtlas the values were 47.7% and 14.9% (best open models 41.9% and 16.8%; Fig. 7). The best open models grounded spine implants, vertebral collapse and listhesis better; for vertebral collapse and listhesis Ossa rarely returned a box (26.9% and 6.5% of positive radiographs) despite AUROCs of 0.922 and 0.875.

### *Fractured bone and side*

Two tasks defined for this study asked Ossa to state where a fracture is in words rather than with a box: naming the fractured bone and naming the side of a hip fracture. On the 536 fracture-positive cases of the SNUH internal test set whose report named the fractured bone (reference bones extracted from the reports by the training-label pipeline), Ossa named a reported bone first in 77.8% (95% CI 74.1 to 81.1), against 52.4–59.0% for five open models (best, Lingshu-32B, 59.0%; difference +18.8 percentage points, 95% CI +14.8 to +23.1, bootstrap by patient; base model 54.7%) and 46.5% for always naming the most frequent fractured bone of the imaged region. Asked which side of a bilateral pelvic radiograph had the hip fracture (500 radiographs from the test half of the SNUBH cohort), Ossa was correct in 97.6% (488 of 500), against 48.8–74.4% for nine open models.

### *Knee grading*

On the 1,656 knees of the knee osteoarthritis test set, asked to choose the Kellgren–Lawrence grade (0–4), Ossa chose the exact grade for 48.7% of knees (79.5% within one grade) and reached a quadratic weighted kappa (QWK) of 0.562; asked to state the grade in free text, with the wording used for knee grading in training, the corresponding values were 54.1%, 81.9% and 0.636 (Table 4). The open models reached QWKs of 0.00 to 0.44 (best, Qwen3.6-35B-A3B), many answering nearly every knee with one or two grades. Most of Ossa’s errors (60%) were off by one grade; Fig. 8 shows examples.

### *Reports*

Ossa, twelve of the open comparators and mvl-rrg-1.0, an open chest radiograph report generator that is not among the twenty-four comparators because it is not built to answer questions or return boxes[34], generated reports for 1,000 cases of the SNUH internal test set and the 209 cases of the Boramae expert set (Table 5). Each generated and reference report was converted into presence labels for the ten findings, and agreement was measured by F1 (Methods). Comparators received a standard report instruction; when given Ossa’s training instruction instead, they still scored below Ossa in micro F1 (best 0.481 on SNUH and 0.357 on Boramae).

On the SNUH cases, Ossa had the highest F1 (micro 0.611, macro 0.357; best open models 0.493 and 0.275), and every difference favored Ossa (95% CIs excluding zero). On the Boramae expert set, Ossa had the highest micro F1 (0.446; GLM-5.3-Flash 0.425, difference not significant) but a significantly lower macro F1 than GLM-5.3-Flash (0.246 against 0.349). Fig. 9 shows four SNUH examples and Appendix G the reports of ten models.

### ***Reader evaluation***

Human readers graded the Findings sections of Ossa’s reports for 100 SNUH test cases, fixed in advance, on a four-point scale adapted from RADPEER[35] (Methods). Six readers graded all 100 cases: two specialists (a radiologist and an orthopedic surgeon), two orthopedic surgery fellows and two medical students. The share of clinically acceptable reports (grade 1 or 2) was 74.0% for the specialists, 69.5% for the fellows and 74.0% for the students (Fig. 10a). Over all six readers, 50.7% of the gradings were grade 1 (accurate, usable without revision), 21.8% grade 2 (minor revision), 19.7% grade 3 (clinically significant discrepancy) and 7.8% grade 4 (unusable); agreement between readers was moderate (mean pairwise quadratic weighted kappa 0.48, range 0.32 to 0.62), and 68 of the 100 reports were judged acceptable by at least four of the six readers. An open VLM grader (DeepSeek-V4.1-Flash), blinded to the model, judged 67% of Ossa’s reports clinically acceptable, against 47% for GLM-5.3-Flash and 43% for Qwen3-VL-32B (Fig. 10b).

## Training data, model size and training length

In ablation runs trained for one-quarter of the training steps of the full run, removing institutional data lowered the SNUH mean AUROC by 0.116 and report F1 by 0.128 relative to a run on the full mixture with the same number of steps, and removing public datasets lowered knee $\kappa$ by 0.358 (Appendix Table A7). Neither the same recipe on Qwen3.5-9B nor three training epochs improved the mean AUROC of the other test sets (0.847 and 0.835, against 0.852 for Ossa; Appendix Table A6).

# DISCUSSION

Ossa, a 4B VLM fine-tuned on institutional and public musculoskeletal data, discriminated ten findings better than every open general or medical VLM we tested (2 to 321B parameters) on the internal test set from its training hospital, and had the highest AUROC on most external tasks, although its advantage varied by task. Because the comparators were used zero-shot, these results show that larger parameter counts alone did not compensate for the absence of adaptation to our musculoskeletal tasks; they do not establish an intrinsic advantage of a smaller architecture. Two gaps remain: discrimination was lower on the spine than on the appendicular regions (mean AUROC 0.768 versus 0.883), and grounding was inconsistent across datasets and findings.

These results extend observations from chest radiography to musculoskeletal radiographs. In chest radiography, a 7-billion-parameter model trained on curated image-report pairs outperformed much larger models in report generation[20]; here a 4-billion-parameter model adapted to musculoskeletal data exceeded open models of up to 321 billion parameters across eight appendicular regions and the spine, and across output formats rather than in one task. Musculoskeletal foundation models have so far been image encoders that need task-specific training[26] or, without it, are limited to matching images with text[27], and MSK-LLaVA writes reports for appendicular radiographs without the spine[28]; Ossa answers yes/no and multiple-choice questions, names the fractured bone and the side of a hip fracture, returns boxes and writes reports from one set of weights. Task-specific models remain the reference for single, well-defined tasks[3–8], and how Ossa compares with them under a common protocol has not been tested.

Converting reports, public labels, boxes, literature figures and CT projections into one set of question-answer pairs let a single model learn many tasks from the same images, and in the ablation each source mainly helped the test sets that resembled it: institutional data supported SNUH discrimination and reports, and public datasets supported the public test sets and knee grading (Appendix Table A7). Removing grading, classification and diagnosis questions reduced SNUBH, CAUH and knee discrimination in two seeds; because this group also held most SNUBH training pairs, the SNUBH drop may reflect the loss of data rather than of the question type. Removing reasoning traces reduced MURA discrimination in two seeds; removing report questions reduced report F1 in one seed (Appendix Table A8 and Appendix F). Removing lettered-option questions and reasoning traces also lowered FracAtlas discrimination in the first seed (−0.076 and −0.053), beyond the descriptive seed bound. These changes were smaller in a second seed (−0.002 and −0.012, respectively; Appendix F). During development, visit-level reports could introduce findings from regions outside the images. Body-part and view classification, session-specific labels and region-restricted reference text addressed this mismatch (Fig. 2d). Removing literature figures improved FracAtlas discrimination in three seeds (+0.034, +0.061 and +0.040; Appendix F), suggesting that training-data composition can affect generalization.

Neither the same recipe on a 9B base model nor three training epochs improved mean AUROC across the other evaluation tasks (Appendix Table A6); with longer training, SNUH discrimination rose from 0.873 after the first epoch to 0.891 after the second and fell to 0.877 after the third, while the mean of the other test sets fell from 0.854 after the first to 0.835 after the third. This pattern is more consistent with overfitting than with a lack of model capacity; more diverse external data during development, rather than larger models or longer training, may be needed to improve generalization.

Ossa was not better on every external set: its FracAtlas fracture AUROC was similar to that of the best open model, and on MURA, whose abnormality label also covers findings outside our ten, five open models were slightly higher. A high AUROC did not guarantee grounding: on FracAtlas fewer than half of Ossa’s boxes were centered on the fracture. For vertebral collapse (compression fracture) on VinDr-SpineXR, Ossa returned a box for only 26.9% of positive radiographs, although its yes/no AUROC for this finding was 0.922. Among those returned boxes, approximately 86% had their center inside a reference box, corresponding to 23.1% of all positive radiographs (Table 3). This separates box-return frequency from localization accuracy conditional on returning a box; it does not establish localization ability in cases without a box. Whether additional box-oriented training improves both requires testing. We expect task-specific models, such as a Kellgren–Lawrence grading model that performed comparably to experienced readers[6], to remain more accurate on their own task. We did not train such classifiers on our labels, because the question here was whether one general-purpose

VLM can learn many musculoskeletal tasks within a single model, answering in language and localizing findings, rather than whether it exceeds a dedicated classifier on each task.

Recent reviews emphasize orthopedic AI across the continuum of care, with prospective validation, uncertainty estimation and workflow integration[36,37]. A compact model that can run within a hospital’s own computing environment may be useful where institutional policies restrict sending radiographs to external AI services. Such deployment could keep images and generated reports within the institution, although its resource requirements and workflow performance need local evaluation.

The results point to a supervised first-pass role. For triage, Ossa discriminated fractures and bone lesions with AUROCs of 0.925 and 0.926 in the SNUH internal test set, and fractures with 0.827 and 0.852 on the Boramae and FracAtlas external sets; averaged over the ten findings, however, its PPV at 90% specificity was 0.334 at the observed prevalences (Fig. 6), so examinations that Ossa marks as positive would still need confirmation, and the threshold would need to be set for each site’s prevalence. For report drafting, 72.5% of reader gradings found its reports clinically acceptable, whereas 27.5% indicated a clinically significant discrepancy (19.7%) or an unusable report (7.8%), so every draft would require review before sign-off. Because Ossa identified the correct side in 97.6% of bilateral hip radiographs, it could also support laterality checks. Ossa was evaluated retrospectively on radiographs only; calibration, prospective clinical use and integration with other clinical data remain to be evaluated.

This study has several limitations. SNUH test labels were extracted from radiology reports with the same LLM-based pipeline used for the training labels, which may favor Ossa, and the pipeline has not yet been validated against manual labels. The same pipeline was applied to the generated reports of all models, although it may miss findings in longer free-text reports. The main findings were, however, supported by evaluations that did not depend on these labels: six readers graded 100 reports directly against the radiographs, and the CAUH and public test sets had their own labels. Validation against radiologists’ direct reading of the test radiographs is planned. Open comparators were evaluated zero-shot with our question wording, and proprietary models were not included (Methods). SmartX[27], a dual image-text encoder, was not compared because it does not answer questions in language, and MSK-LLaVA[28] because it does not support the question-based scoring, spine examinations or box outputs used here. Rare findings such as dislocation had few training examples, and reports came from a single institution; data from further institutions, including Boramae, are being added. The VLM grader also helped structure part of the training labels, and all six readers were co-authors who graded only Ossa’s reports. Performance was not analyzed by age, sex or radiography equipment.

In the reader grading, the most frequent errors were missed findings and descriptions of findings not visible on the radiographs (each recorded for 44 of the 165 reader-report assessments assigned grade 3 or 4), including inaccurate descriptions of postoperative status. Ossa’s reports follow the short conclusion style of SNUH reports and are therefore brief.

In conclusion, Ossa, a 4-billion-parameter vision-language model fine-tuned on curated musculoskeletal question-answer pairs, exceeded 24 open general and medical VLMs of 2 to 321 billion parameters on most findings and body regions, internally and on several external test sets, although generalization and localization varied by task. These findings suggest that, for these tasks, adaptation to curated musculoskeletal data mattered more than model size alone: converting institutional reports and public labels into one set of question-answer pairs let a compact model learn many tasks. Because a model of this size can be run on hospital servers, keeping radiographs within the institution, it could serve under physician supervision as a first-pass reader that prioritizes suspected fractures and bone lesions, proposes knee osteoarthritis grades and drafts reports. Clinically significant errors in reader grading and inconsistent grounding mean that every output requires review, and prospective multicenter validation is needed before clinical use.

# METHODS

## Training data

The training mixture contained 2,359,357 question-answer pairs on 1.18 million images (Fig. 2): 815,788 binary questions, answered yes or no (527,098 of them on ten findings: fracture, orthopedic hardware, degeneration, bone lesion, osteopenia, calcification, malalignment, effusion, subluxation and dislocation) and 1,543,569 other items (multiple-choice questions, reports, boxes, reasoning traces and short answers). Seoul National University Hospital (SNUH; tertiary referral hospital) contributed 65.2%, the training half of a hip fracture cohort from Seoul National University Bundang Hospital (SNUBH) 0.7%, public datasets 12.6%, textbooks, literature figures and open case collections 15.8%, CT-derived radiographs 4.0% and text-only knowledge questions 1.7%. SNUH training radiographs were acquired during 2014–2023. Pediatric images were excluded except a bone-tumor dataset and 229 pairs of a lumbar spine landmark set (BUU-LSPINE[38]). How labels and questions were made and checked for each source is summarized in Appendix Table A3.

## Model

The model was Qwen3.5-4B[32] with low-rank adaptation (LoRA)[33] adapters (rank 16, $\alpha$ 32, dropout 0.05); the last eight vision blocks (17–24, corresponding to zero-based indices 16–23) and the vision-language projector were also trainable (149M trainable parameters; Fig. 3). Training used up to six images per question and about 1,024 visual tokens per image, a global batch of 48 on 12 B300 GPUs, a learning rate of $8.5 \times 10^{-5}$ and one epoch (49,153 steps) in a single stage from the base model, with image degradations as augmentation. The final checkpoint after one epoch was used without checkpoint selection, and results are reported for the first training seed (seed 0); the other two seeds are reported in Appendix Table A6.

To identify which data contributed, the model was retrained for one-quarter of the training steps of the full run after removing each data source or question type, with one to three seeds, and compared with a run on the full mixture trained for the same number of steps (Appendix F). The same recipe was also applied to Qwen3.5-9B, and the 4B recipe was trained for three epochs (Appendix E).

## Label construction

All sources were converted into question-answer pairs with one fixed recipe (Appendix Table A3). The ten findings of the eight appendicular regions and the ten spine findings were defined separately (Appendix Table A2); a finding was labeled present when the report stated it and absent when the report negated it or did not mention it. SNUH radiology reports were structured by DeepSeek-V4.1-Flash, an open-weight model run on institutional servers, and ten-finding labels were extracted from the structured records by fixed rules, per reading session with all its views. DeepSeek-V4.1-Flash was selected because it could be run entirely on institutional servers and performed best among the locally deployable models we compared during development. Labels, masks and boxes of public datasets were converted into questions by templates.

## Evaluation sets

Training and test data were separated at the patient level. The SNUH test set comprised radiographs acquired in 2024. Patient identifiers were used to identify overlap, and patients included in the training data were excluded from the test set. Test sets were classified as internal when their source was used in training, and external when the institution or dataset was never used in training. The SNUH internal test set comprised eight appendicular regions (3,846 cases from 3,502 patients) and a spine split (2,000 cases from 1,818 patients). The SNUBH hip fracture cohort was split by patient into a training half and a test half (1,950 radiographs, 1,817 with fracture). The official VinDr-SpineXR test split was also classified as internal. No image of this test split, including VinDr-SpineXR images redistributed in SpineBench, was used in training. Report generation was evaluated on 1,000 cases of 966 patients of the SNUH internal test set. External test sets comprised Chung-Ang University Hospital (CAUH), Boramae, FracAtlas, the MURA validation split and a knee osteoarthritis test set derived from the Osteoarthritis Initiative (1,656 knees)[11]. Knee grading was trained on other knee datasets (MRKR[39], a digital knee radiograph set[40] and SNUH); no radiograph derived from the Osteoarthritis Initiative was used in training. The CAUH set comprised 355 hip-fracture radiographs (2019–2023) labeled by three readers with a box and a subtype; the 328 fractures on 327 radiographs to which at least two readers gave the same subtype were kept, with the median box. The Boramae expert set comprised 250 radiographs (209 cases) from 2023 with expert-reviewed reports. For the CAUH box-prompted questions, every radiograph contains a hip fracture, and negatives for “fracture in the box” were the same box mirrored onto the opposite hip.

## Evaluation

Each binary question was scored by the logit of “yes” minus that of “no” at the next token after the answer prompt, after checking that each answer was a single token in the model’s tokenizer; this difference is the log-odds of the next-token probability renormalized over “yes” and “no”[41], similar to scoring by the probability of “yes” alone[42]. Mean AUROC is the unweighted mean over findings. Because finding prevalence differs between body regions, AUROC on the SNUH appendicular test set was also computed within each region, for cells with at least ten positives and ten negatives. All models received the same radiographs and question wording; each model resized and tokenized the images with its official processor and used its official chat template; prompts are listed in Appendix Table A1. Proprietary models were not evaluated: institutional radiographs could not be sent to external services, their versions cannot be fixed for later reproduction, and the logit-based scoring needs next-token logits that their interfaces do not uniformly provide. The comparison therefore covers open models that a hospital can run on its own servers. For grounding, boxes were requested in 0–1,000 image coordinates and rescaled to the original image; the first box of each answer was compared with the nearest reference box by IoU and by whether its center lay inside it. An answer without a valid box counted as a failure, and all positive radiographs remained in the denominator. Reports were generated greedily; the reference report was the original report restricted to the imaged region (cleaned reference); generated and reference reports were converted into presence labels of the ten findings by the training-label pipeline (a finding not mentioned counted as absent), and micro and macro F1 were computed.

## Reader evaluation

Six readers graded Ossa’s reports independently: two specialists, a board-certified radiologist of the Department of Radiology, SMG-SNU Boramae Medical Center (more than 10 years of experience), and a board-certified orthopedic surgeon of the Department of Orthopaedic Surgery, SNUH (more than 10 years of experience); two orthopedic surgery fellows of SNUH; and two medical students. The 100 cases were drawn at random from the report test set before any grading, stratified by body region: 11 cases for each of the eight appendicular regions and 12 spine examinations of the same test patients. Cases with an empty or truncated comparator report were excluded during initial case selection. Subsequent case replacements, including examinations with a single non-frontal radiograph, were completed before any grading.

Readers saw the radiographs and the Findings section of Ossa’s report, without the model’s name; the reference report was available on request, and the order of cases was randomized for each reader. Each report received one of four grades adapted from RADPEER[35], using its distinction between discrepancies unlikely and likely to be clinically significant and adding a grade for unusable reports: 1, accurate, usable without revision; 2, discrepancy that is not clinically significant, such as wording or a minor omission or error that needs only minor revision and would not change patient management; 3, clinically significant discrepancy, an error that needs major revision and could change patient management; 4, unusable, misleading or describing another body region or examination. For grades 3 and 4, readers could mark the type of error (laterality, missed finding, finding not on the radiographs, location). Reports graded 1 or 2 were counted as clinically acceptable. Agreement between readers was summarized by pairwise quadratic weighted kappa. To compare models, DeepSeek-V4.1-Flash graded the reports of Ossa, GLM-5.3-Flash and Qwen3-VL-32B on the same scale, given the radiographs and the reference report but not the model’s name. The readers thus measured the clinical acceptability of Ossa’s reports, and the grader compared models. Readers did not grade the comparators’ reports: their length and style differ markedly from Ossa’s short, SNUH-style reports (Fig. 9; Appendix G), so readers would recognize the source model and a human comparison would be biased.

## Prevalence adjustment

Sensitivity at 90% specificity was read from each ROC curve, and $PPV = Se \cdot \pi / [Se \cdot \pi + 0.10(1 - \pi)]$; AUPRC is the average precision with negatives reweighted to prevalence $\pi$.

## Statistics

Ninety-five percent confidence intervals were estimated using patient-level bootstrap resampling (1,000 resamples), with study-level resampling for the Boramae dataset. For Ossa’s finding-specific AUROCs in the SNUH appendicular test set (Appendix Table A4), 500 bootstrap resamples were used. Paired AUROC comparisons were performed using DeLong’s test[43] with clustered variance estimation[44]. P values were adjusted for multiple comparisons using the Holm method within each table. Confidence intervals for differences were not adjusted for multiplicity.

## Data and code availability

Institutional radiographs and reports are not publicly available because of patient privacy protection; FracAtlas, MURA, VinDr-SpineXR and the knee osteoarthritis dataset are available from their providers[9–12]. Code for training and evaluation and the full text of all prompts will be made publicly available after publication. Permission was obtained from Radiopaedia.org (ID: 202609-4102) prior to research being undertaken, for ontology- and retrieval-oriented model development and to reproduce the case image in Fig. 2. Under this permission, weights trained with Radiopaedia content are not released; the released weights will therefore be trained with the same recipe without the Radiopaedia cases (5.0% of training pairs). In the quarter-budget ablation, the seed-averaged change in every metric after removing these cases stayed within the seed variation (Appendix Table A7).

# AUTHOR CONTRIBUTIONS

J.K. performed the experiments and wrote the original draft. D.H.K. and D.H.R. (specialists), C.J. and C.W.P. (orthopedic surgery fellows), and J.S. and S.K. (medical students) graded the generated reports. D.H.R. and D.H.K. provided clinical feedback on the manuscript. Y.S. provided technical feedback on the manuscript. Y.K. and G.L. identified candidate models and relevant datasets. S.L. and H.-I.K. reviewed and edited the manuscript. D.H.R. and Y.-G.K. jointly supervised the study and critically reviewed and revised the manuscript.

# FUNDING

This work was supported by National Research Foundation of Korea (NRF) grants funded by the Korean government (MSIT) (grant nos. RS-2026-25490416 and RS-2024-00343630). GPU resources for this research were provided through the “Advanced GPU Utilization Support Program” funded by the Government of the Republic of Korea (Ministry of Science and ICT, No. 2088201633-16) and by an Institute of Information & Communications Technology Planning & Evaluation (IITP, AI Computing Support Project for R&D) grant funded by the Korean government (MSIT) (Integrating X-ray, MRI, and Arthroscopy: A Multi-Agent Foundation Model for Musculoskeletal Disease Reasoning and Longitudinal Analysis, 30%). This research was also supported by a grant from the Boston-Korea Innovative Research Project through the Korea Health Industry Development Institute (KHIDI), funded by the Ministry of Health & Welfare, Republic of Korea (grant no. RS-2024-00403047).

# COMPETING INTEREST

Du Hyun Ro is the founder, Chief Executive Officer and equity holder of CONNECTEVE Co., Ltd., a company developing medical artificial intelligence and surgical robotics solutions; CONNECTEVE had no role in the design of the study, data collection, analysis, interpretation of data or the writing of this manuscript. Du Hyun Ro also serves as the Managing Editor of Clinics in Orthopedic Surgery. The other authors declare no competing interests.

# FIGURE LEGENDS

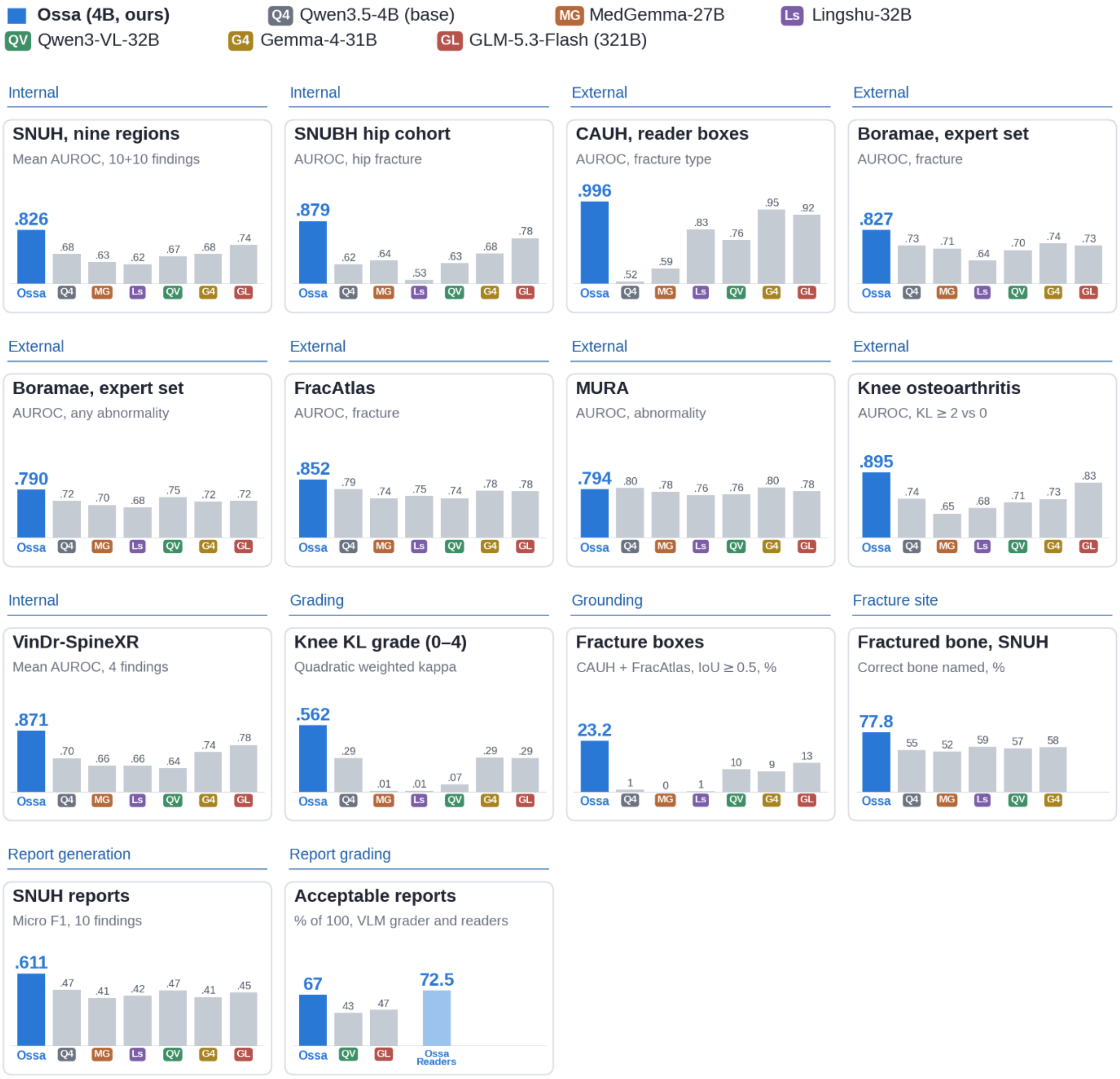

**Figure 1. Ossa against six open VLMs across tasks.** All models received the same images and questions. SNUH, mean of the appendicular and spine AUROCs; fracture boxes, share of first boxes with IoU≥0.5 on CAUH and FracAtlas fracture radiographs; acceptable reports, share of 100 SNUH reports graded clinically acceptable by DeepSeek-V4.1-Flash and, for Ossa, by human readers (light bar). Full results in Tables 2–5. Fractured bone: GLM-5.3-Flash not evaluated. Fracture boxes: CAUH and FracAtlas pooled.

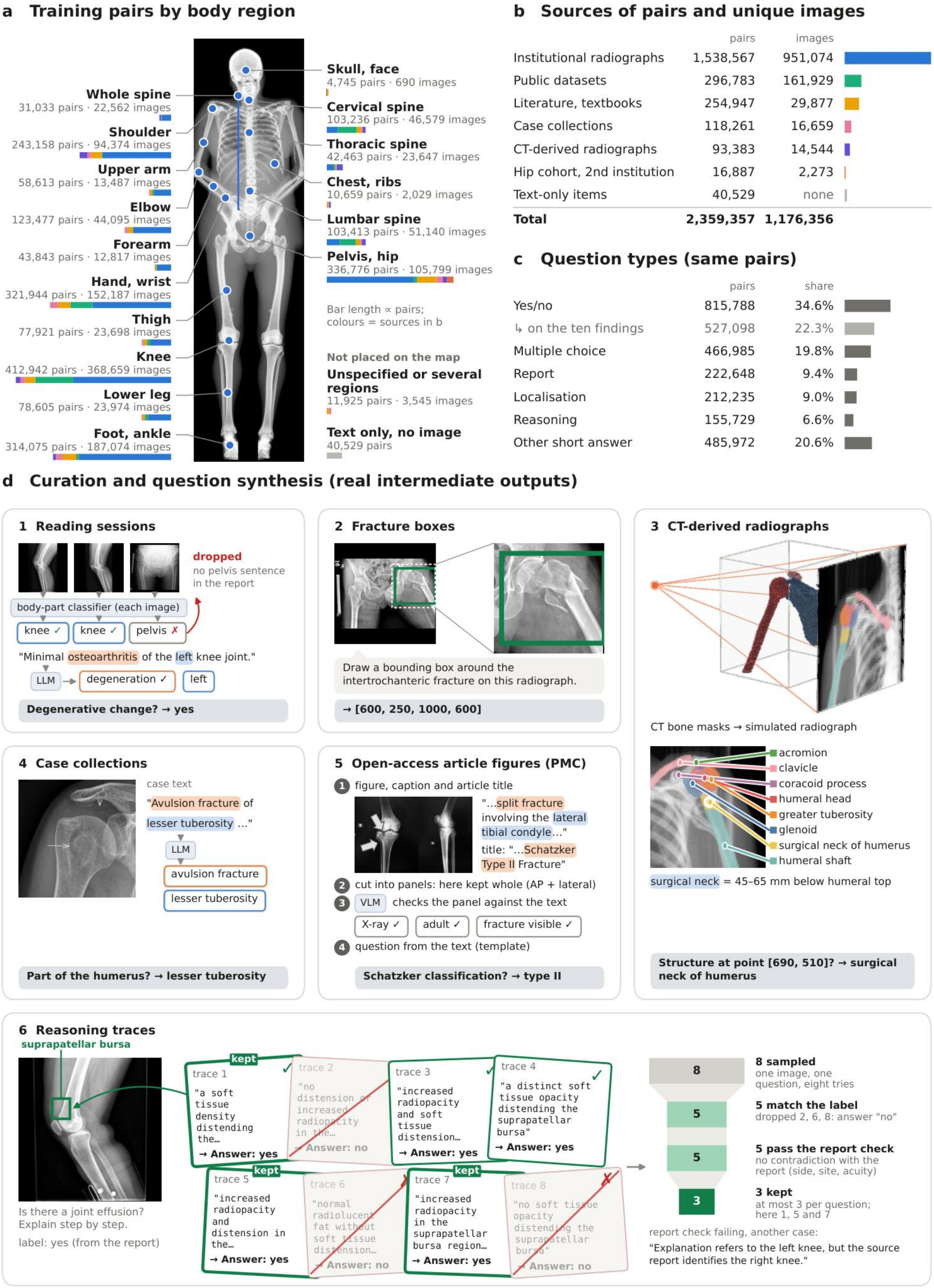

**b Sources of pairs and unique images**

| | pairs | images |
|---|---|---|
| Institutional radiographs | 1,538,567 | 951,074 |
| Public datasets | 296,783 | 161,929 |
| Literature, textbooks | 254,947 | 29,877 |
| Case collections | 118,261 | 16,659 |
| CT-derived radiographs | 93,383 | 14,544 |
| Hip cohort, 2nd institution | 16,887 | 2,273 |
| Text-only items | 40,529 | none |
| **Total** | **2,359,357** | **1,176,356** |

**c Question types (same pairs)**

| | pairs | share |
|---|---|---|
| Yes/no | 815,788 | 34.6% |
| ↳ on the ten findings | 527,098 | 22.3% |
| Multiple choice | 466,985 | 19.8% |
| Report | 222,648 | 9.4% |
| Localisation | 212,235 | 9.0% |
| Reasoning | 155,729 | 6.6% |
| Other short answer | 485,972 | 20.6% |

**Figure 2. Training data: body regions, sources, question types and curation.** (a) Pairs and unique images per body region; bars split each region’s pairs by source (colors as in b). Skull and chest images were used in training but are not among the nine evaluated regions. (b) Pairs and unique images per source. The category labeled “Literature, textbooks” in the panel corresponds to “Textbooks, literature

and case collections” in Tables A3 and A7; Radiopaedia cases are a separate source. (c) Question types; the indented row is the subset of binary questions on the ten findings. (d) One example per curation step, with the highlighted source text (orange, finding; blue, side or location), the extracted values and the resulting question and answer: (1) body-part and view classification and report structuring by DeepSeek-V4.1-Flash (the pelvis image is from another examination); (2) boxes for hip findings proposed by three open VLMs (Qwen3-VL-8B, Qwen3-VL-32B and DeepSeek-V4.1-Flash) and kept after review by DeepSeek-V4.1-Flash; (3) radiographs projected from CT segmented by TotalSegmentator[45]; (4, 5) case-collection records and literature figures with template questions; (6) reasoning traces from DeepSeek-V4.1-Flash, kept only when the answer matched the label (rejection sampling[46]) and checked against the report. The LLM and VLM labels in panel d refer to DeepSeek-V4.1-Flash. Counts for each step are in Appendix Table A3 and image credits in Appendix B. SNUH images and report text were checked for identifiers.

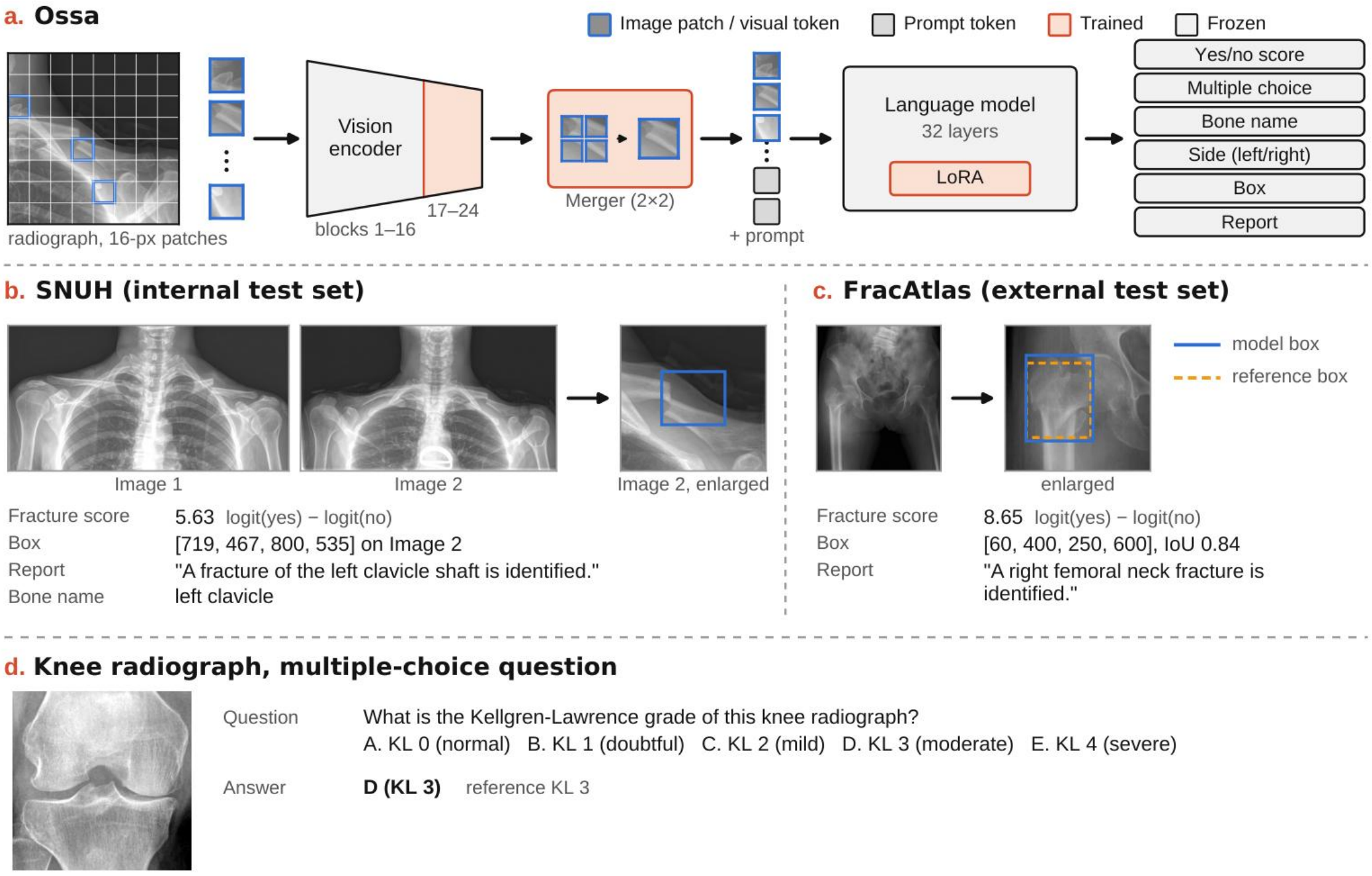

**Figure 3. Ossa and example outputs.** (a) The radiograph is divided into 16-pixel patches (visual tokens), which pass through the vision encoder (blocks 17–24 trained), the trained vision-language projector and the language model with LoRA adapters; the model answers each task evaluated in this study in its own format: a yes/no score, a multiple-choice option, the name of the fractured bone, the side of a hip fracture, a box or a report; panels b–d show outputs for tasks evaluated on that kind of data. (b) An examination of the SNUH internal test set with two radiographs (report: displaced midshaft clavicle fracture). (c) A FracAtlas radiograph[10] (dashed, reference box). (d) A knee radiograph from the knee osteoarthritis test set[11] answered with the multiple-choice Kellgren–Lawrence question (also shown in Fig. 8).

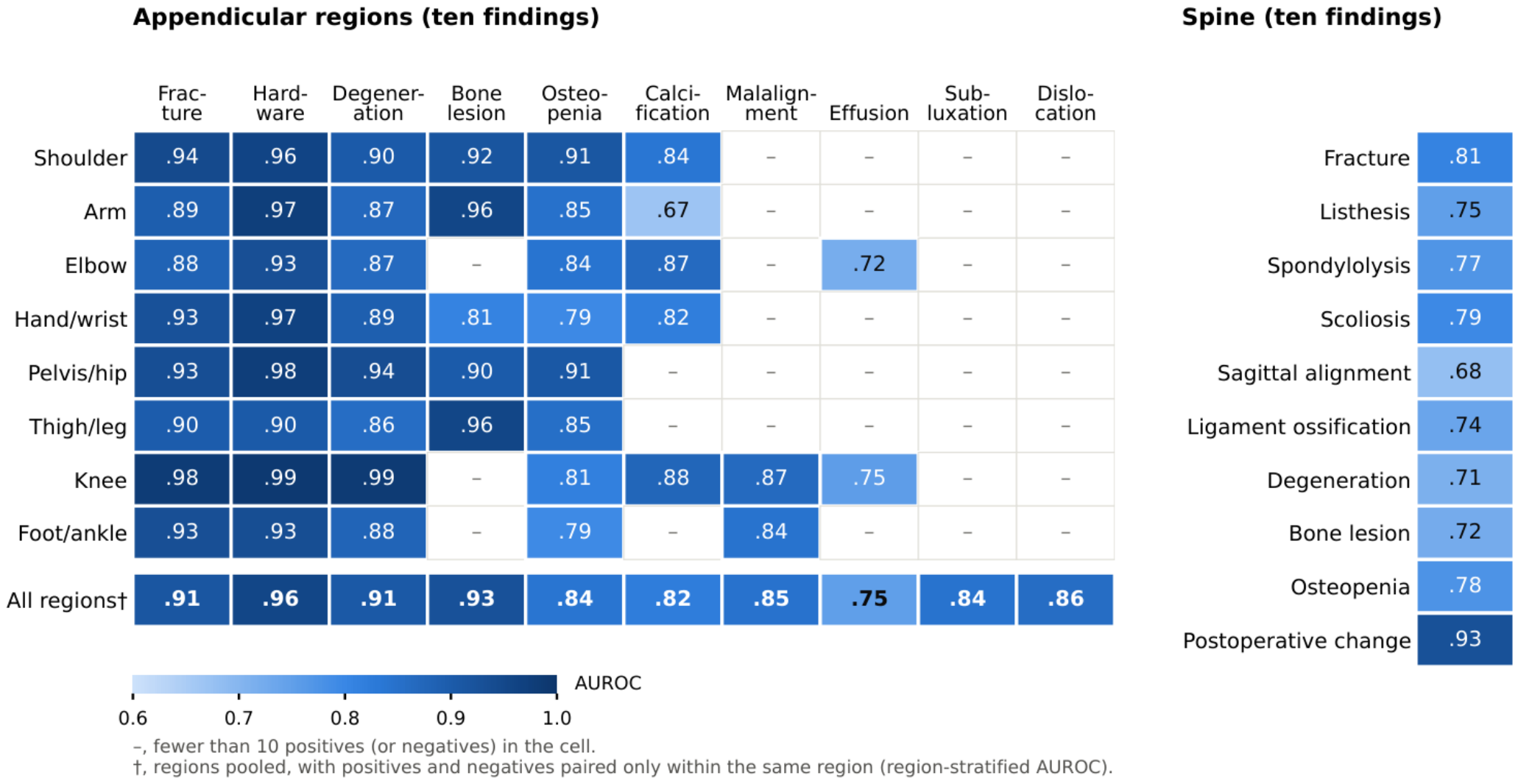

**Appendicular regions (ten findings)**

| | Fracture | Hardware | Degeneration | Bone lesion | Osteopenia | Calcification | Malalignment | Effusion | Subluxation | Dislocation |
|---|---|---|---|---|---|---|---|---|---|---|
| Shoulder | .94 | .96 | .90 | .92 | .91 | .84 | – | – | – | – |
| Arm | .89 | .97 | .87 | .96 | .85 | .67 | – | – | – | – |
| Elbow | .88 | .93 | .87 | – | .84 | .87 | – | .72 | – | – |
| Hand/wrist | .93 | .97 | .89 | .81 | .79 | .82 | – | – | – | – |
| Pelvis/hip | .93 | .98 | .94 | .90 | .91 | – | – | – | – | – |
| Thigh/leg | .90 | .90 | .86 | .96 | .85 | – | – | – | – | – |
| Knee | .98 | .99 | .99 | – | .81 | .88 | .87 | .75 | – | – |
| Foot/ankle | .93 | .93 | .88 | – | .79 | – | .84 | – | – | – |
| All regions† | **.91** | **.96** | **.91** | **.93** | **.84** | **.82** | **.85** | **.75** | **.84** | **.86** |

–, fewer than 10 positives (or negatives) in the cell.
†, regions pooled, with positives and negatives paired only within the same region (region-stratified AUROC).

**Spine (ten findings)**

| | |
|---|---|
| Fracture | .81 |
| Listhesis | .75 |
| Spondylolysis | .77 |
| Scoliosis | .79 |
| Sagittal alignment | .68 |
| Ligament ossification | .74 |
| Degeneration | .71 |
| Bone lesion | .72 |
| Osteopenia | .78 |
| Postoperative change | .93 |

**Figure 4. AUROC of Ossa by body region and finding, SNUH internal test set.** Left, ten findings in eight appendicular regions; right, ten spine findings. All regions: regions pooled, with positives and negatives paired only within the same region (region-stratified AUROC). ‘–‘, fewer than ten positives or negatives in the cell. Arm, upper arm and forearm; Thigh/leg, thigh and lower leg.

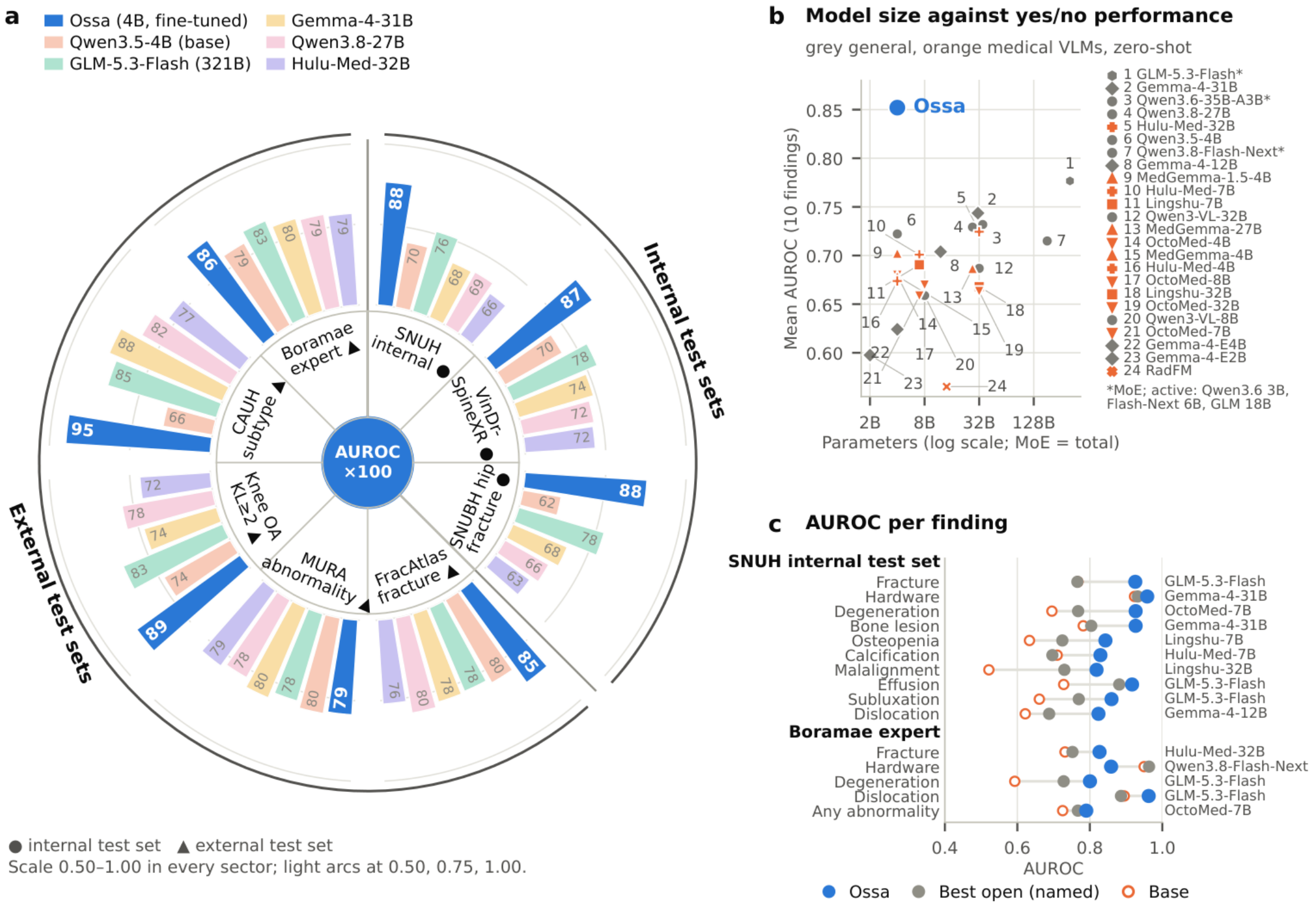

**Figure 5. Discrimination against open VLMs used zero-shot.** (a) AUROC by evaluation group (bar labels AUROC×100), on the same radial scale (0.50–1.00) in every sector, for Ossa, its base model and the four open models with the highest mean over the eight sectors (three general, one medical): internal test sets: SNUH internal test set (mean of ten findings), VinDr-SpineXR (mean of four findings) and SNUBH hip fracture; external test sets: FracAtlas, MURA, knee osteoarthritis (KL≥2 versus 0), CAUH box-prompted fracture subtype and Boramae expert set. •, internal test set; ▲, external test set. (b) Mean AUROC over the ten non-SNUH tasks of Appendix Table A6 against nominal parameter count, all twenty-four open models (log scale; effective size for Gemma-4-E2B and Gemma-4-E4B; mixture-of-experts models (*) at total size, active size in the key); gray, general and orange, medical VLMs, both zero-shot; marker shape, model family; numbers rank the open models by this mean (key at right). (c) AUROC per finding at SNUH and on the Boramae expert set: Ossa, best open model other than the base model per finding (named) and base model.

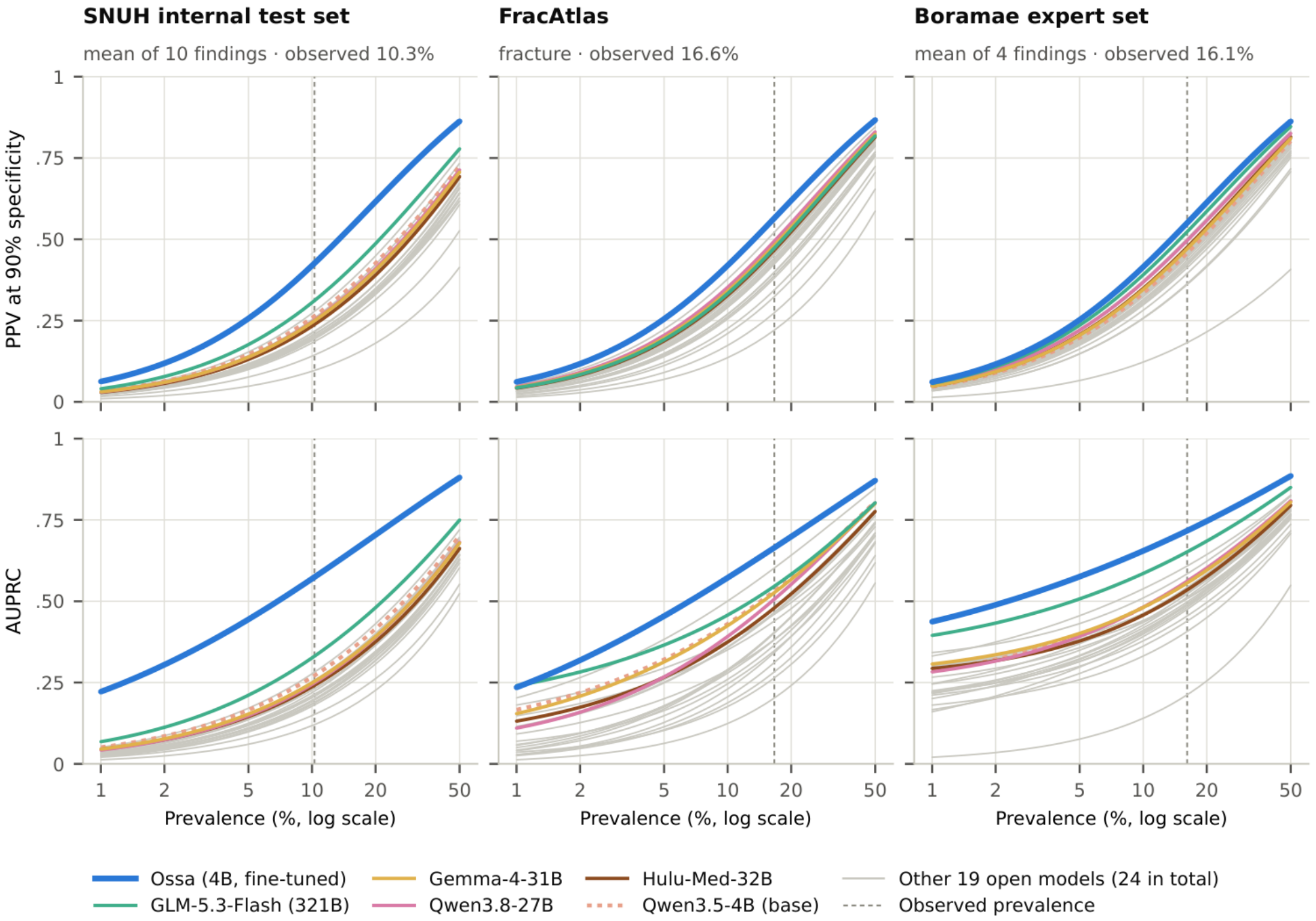

**Figure 6. Positive predictive value at 90% specificity and AUPRC against prevalence** (1–50%, log scale) for Ossa and 24 open models on the SNUH internal test set (mean of ten findings), FracAtlas fracture and the Boramae expert set. Colored lines: Ossa, the base model (dotted) and the four open models of Fig. 5a; gray lines: the other open models. Dotted vertical line: observed prevalence of the set. Computation in Methods. Values in the text are computed at each finding’s own prevalence and then averaged.

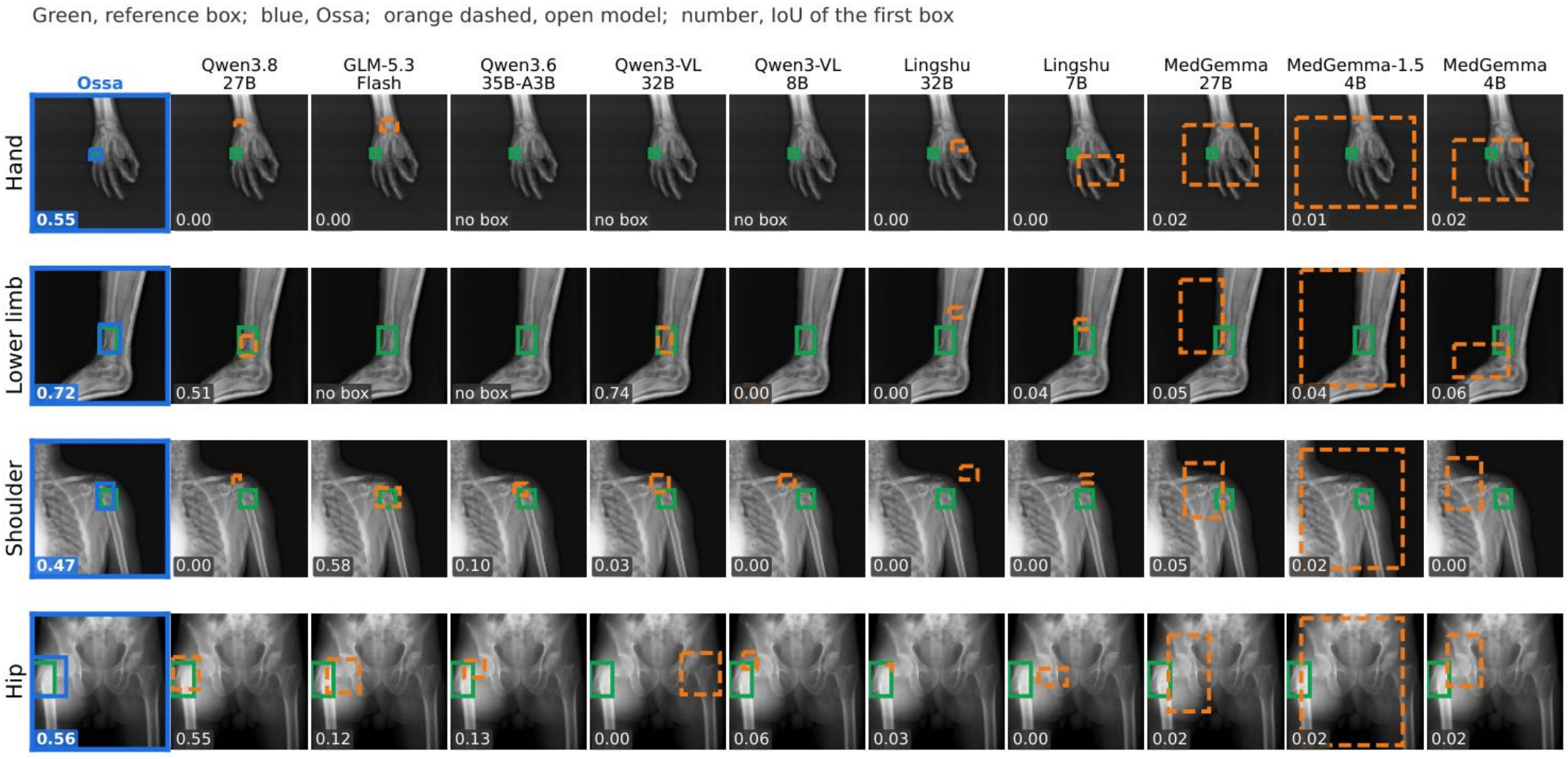

**Figure 7. Fracture grounding by Ossa and ten open models on FracAtlas radiographs of four body parts.** Green, reference box; blue, first box of Ossa; orange dashed, first box of each open model; number, IoU with the reference box. Examples where Ossa’s box overlapped the reference; aggregate results in Table 3.

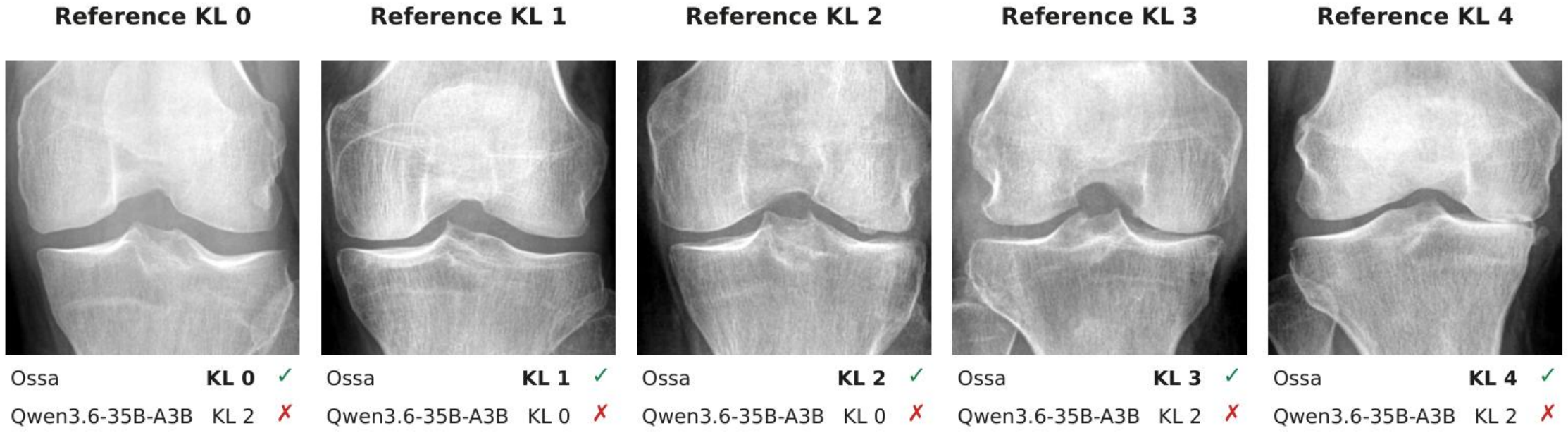

**Figure 8. Knee grading examples, one per reference Kellgren–Lawrence grade.** Grades chosen by Ossa and by the best open model (Qwen3.6-35B-A3B). Examples where Ossa was correct and the comparator was not; aggregate results in Table 4.

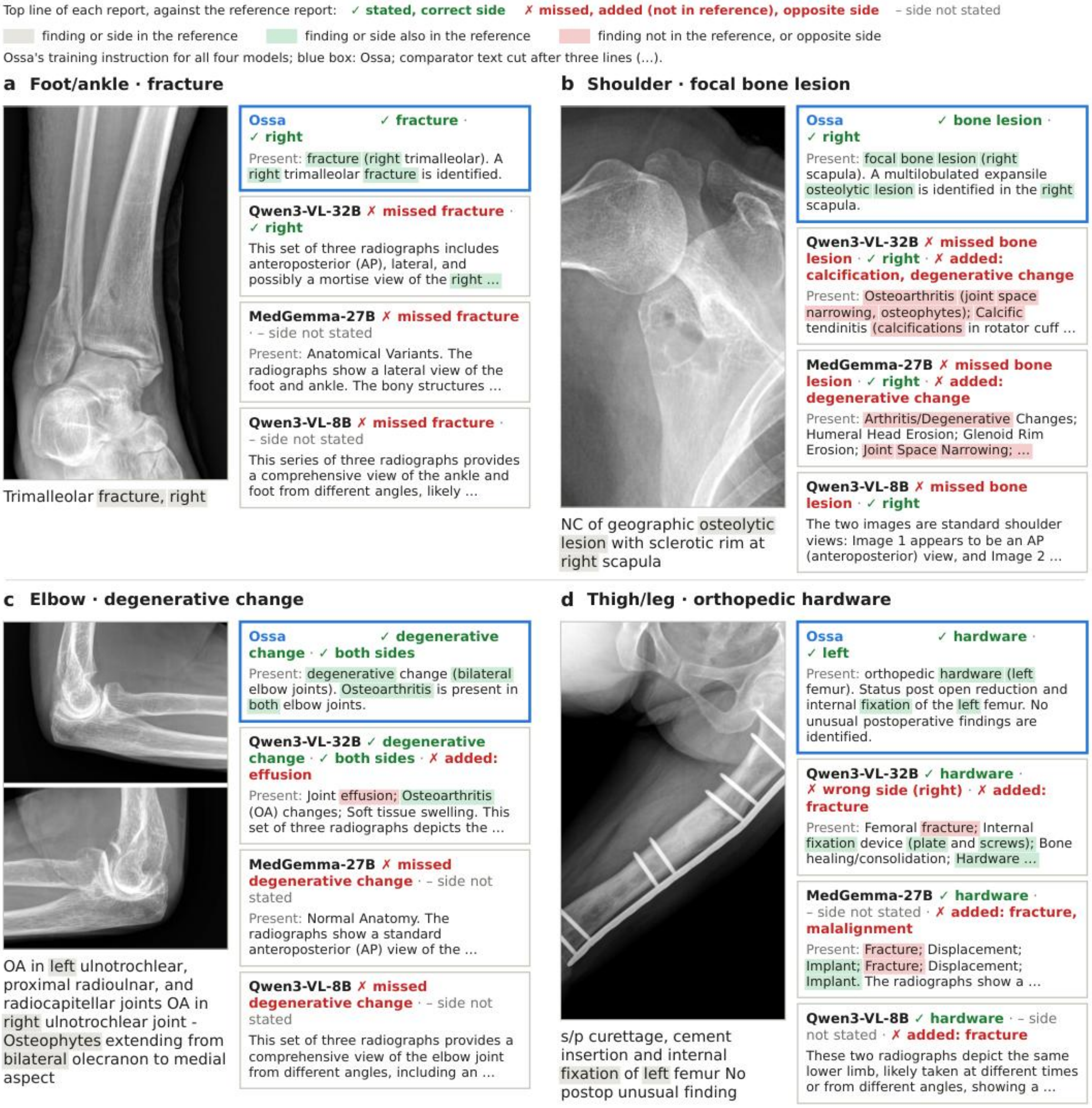

**Figure 9. Report generation examples from SNUH test cases** (a, foot and ankle fracture; b, shoulder focal bone lesion; c, elbow degenerative change; d, thigh and leg orthopedic hardware). One view per case (both lateral views for the bilateral elbow case in c), the reference report and the reports of Ossa (blue box) and three open models; the top line of each report marks agreement with the reference findings. Examples where Ossa’s findings matched the reference; aggregate results in Table 5.

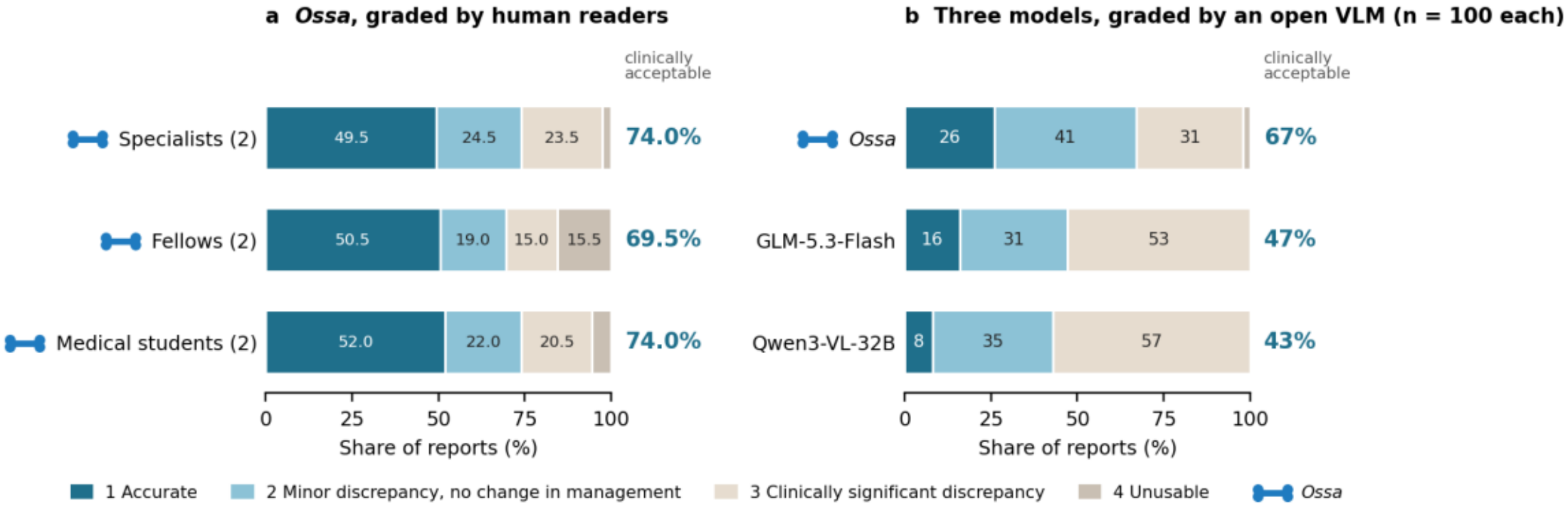

**Figure 10. Grading of generated reports on 100 SNUH test cases.** Share of reports by grade; number at right, clinically acceptable reports (grade 1 or 2). (a) Ossa’s reports graded by six readers, averaged within each reader group (number of readers in brackets). (b) Reports of Ossa and two open models graded by DeepSeek-V4.1-Flash, blinded to the model identity.

# TABLES

**Table 1.** Open comparator models, all used zero-shot. All 24 were evaluated on appendicular radiographs, and ten were also evaluated on spine radiographs (Appendix Table A4b). Parameters: nominal (Gemma-4-E2B and Gemma-4-E4B, effective; mixture-of-experts models, total). SNUH, SNUH internal test set; Other, other test sets (Table 2); KL, knee grading (Table 4); Loc, grounding (Table 3); –, no box output. Qwen3.8-27B, Qwen3.6-35B-A3B, Qwen3.8-Flash-Next and GLM-5.3-Flash refer to the 2026 releases. Additional model variants were obtained from Hugging Face (OctoMed/OctoMed-4B, -8B and -32B, and ZJU-AI4H/Hulu-Med-4B); MedGemma-1.5-4B is described in its technical report[47].

| Model | Params | SNUH | Other | KL | Loc | Model | Params | SNUH | Other | KL | Loc |
|---|---|---|---|---|---|---|---|---|---|---|---|
| *General* | | | | | | *Medical* | | | | | |
| Qwen3.5-4B (base) | 4B | ✓ | ✓ | ✓ | ✓ | MedGemma-4B[24] | 4B | ✓ | ✓ | ✓ | ✓ |
| Gemma-4-E2B | 2B | ✓ | ✓ | ✓ | ✓ | MedGemma-1.5-4B | 4B | ✓ | ✓ | ✓ | ✓ |
| Gemma-4-E4B | 4B | ✓ | ✓ | ✓ | ✓ | MedGemma-27B | 27B | ✓ | ✓ | ✓ | ✓ |
| Qwen3-VL-8B | 8B | ✓ | ✓ | ✓ | ✓ | Lingshu-7B | 7B | ✓ | ✓ | ✓ | ✓ |
| Gemma-4-12B | 12B | ✓ | ✓ | ✓ | ✓ | Lingshu-32B | 32B | ✓ | ✓ | ✓ | ✓ |
| Gemma-4-31B | 31B | ✓ | ✓ | ✓ | ✓ | OctoMed-4B, 7B, 8B[46] | 4–8B | ✓ | ✓ | ✓ | ✓ |
| Qwen3-VL-32B | 32B | ✓ | ✓ | ✓ | ✓ | OctoMed-32B | 32B | ✓ | ✓ | ✓ | ✓ |
| Qwen3.8-27B | 27B | ✓ | ✓ | ✓ | ✓ | Hulu-Med-4B, 7B[48] | 4–7B | ✓ | ✓ | ✓ | ✓ |
| Qwen3.6-35B-A3B | 35B | ✓ | ✓ | ✓ | ✓ | Hulu-Med-32B | 32B | ✓ | ✓ | ✓ | ✓ |
| Qwen3.8-Flash-Next | 180B | ✓ | ✓ | ✓ | ✓ | RadFM[22] | 14B | ✓ | ✓ | ✓ | – |
| GLM-5.3-Flash | 321B | ✓ | ✓ | ✓ | ✓ | | | | | | |

**Table 2.** AUROC of Ossa, the base model (Qwen3.5-4B) and the best of the other twenty-three open models on each row (named). •, internal test set; ▲, external test set. SNUH: mean AUROC of ten findings; for the spine, the best of ten open models. CAUH: questions about a reader-drawn box. Knee: Kellgren–Lawrence grade ≥2 versus 0. $^{*}$Ossa higher than the best open model (DeLong test, Holm-corrected). Bold: highest in the row.

| Test set | Task | Ossa | Base | Best open | (model) |
| --- | --- | --- | --- | --- | --- |
| • SNUH internal, appendicular (3,502 patients) | Mean of 10 findings | **0.883** | 0.704 | 0.759 | GLM-5.3-Flash |
| • SNUH internal, spine (1,818 patients) | Mean of 10 findings | **0.768** | 0.655 | 0.714 | GLM-5.3-Flash |
| • SNUBH hip cohort, test split | Fracture | **0.879**$^{*}$ | 0.620 | 0.776 | GLM-5.3-Flash |
| • VinDr-SpineXR test split | Osteophytes | **0.929**$^{*}$ | 0.625 | 0.782 | GLM-5.3-Flash |
| | Disc narrowing | **0.757**$^{*}$ | 0.616 | 0.654 | Hulu-Med-32B |
| | Vertebral collapse | **0.922** | 0.800 | 0.910 | GLM-5.3-Flash |
| | Listhesis | **0.875** | 0.773 | 0.820 | Gemma-4-31B |
| ▲ CAUH, box-prompted (328 fractures) | Box vs mirrored box | **0.990**$^{*}$ | 0.868 | 0.962 | GLM-5.3-Flash |
| | Intertrochanteric vs neck | **0.996**$^{*}$ | 0.517 | 0.949 | Gemma-4-31B |
| | Displaced vs impacted | **0.903** | 0.794 | 0.813 | Gemma-4-31B |
| ▲ Boramae expert set (209 cases) | Fracture | **0.827** | 0.731 | 0.752 | Hulu-Med-32B |
| | Any abnormality | **0.790** | 0.725 | 0.767 | OctoMed-7B |
| ▲ FracAtlas | Fracture | **0.852** | 0.795 | 0.840 | MedGemma-1.5-4B |
| ▲ MURA | Abnormality | 0.794 | 0.801 | **0.808** | Qwen3.6-35B-A3B |
| ▲ Knee osteoarthritis (1,360 knees) | KL ≥2 vs 0 | **0.895**$^{*}$ | 0.736 | 0.834 | GLM-5.3-Flash |

**Table 3.** Grounding of findings on positive radiographs (%). IoU≥0.5 and Center, first box against the nearest reference box (Methods), with missing or invalid boxes counted as failures and all positive radiographs included in the denominator. Best open, highest value in each column among the open models other than the base model that return boxes (Table 1). Bold: highest of Ossa, best open and base.

| | Radiographs / | Ossa | | Best open | | Base | |
|---|---|---|---|---|---|---|---|
| | boxes | IoU≥0.5 | Center | IoU≥0.5 | Center | IoU≥0.5 | Center |
| ▲ CAUH hip fracture | 327 / 328 | **41.6** | **89.9** | 24.5 | 67.3 | 2.8 | 31.5 |
| ▲ FracAtlas fracture | 719 / 924 | 14.9 | **47.7** | **16.8** | 41.9 | 0.4 | 9.5 |
| • VinDr surgical implant | 64 / 107 | 64.1 | 73.4 | **68.8** | **98.4** | 7.8 | 67.2 |
| • VinDr osteophytes | 878 / 2,996 | **29.6** | **59.0** | 0.6 | 10.1 | 0.0 | 1.4 |
| • VinDr disc narrowing | 148 / 231 | **39.9** | **64.2** | 2.7 | 16.2 | 0.0 | 2.0 |
| • VinDr vertebral collapse | 52 / 69 | 17.3 | 23.1 | **30.8** | **46.2** | 0.0 | 11.5 |
| • VinDr listhesis | 62 / 69 | 0.0 | 3.2 | **4.8** | **35.5** | 0.0 | 4.8 |

**Table 4.** Knee Kellgren–Lawrence grading on 1,656 test knees (grades 0–4: 639, 296, 447, 223, 51). QWK, quadratic weighted kappa. Bold: highest in each column; all models in Appendix Table A5.

| Model | Question format | Accuracy | Within one grade | QWK |
| --- | --- | --- | --- | --- |
| Ossa | Multiple choice | 0.487 | 0.795 | 0.562 |
| Ossa | Free text | **0.541** | **0.819** | **0.636** |
| Best open: Qwen3.6-35B-A3B | Multiple choice | 0.415 | 0.672 | 0.437 |
| Base: Qwen3.5-4B | Multiple choice | 0.248 | 0.698 | 0.287 |

**Table 5. Generated reports.** Open models were given a neutral report instruction (“Write the findings and impression of a radiology report for these radiographs.”), as is usual when general and medical VLMs are compared on report generation; Ossa was given the instruction used in its training (“First list each finding as present or absent, then describe the radiographic findings of this examination.”). Micro and macro F1: ten finding labels extracted from the generated and the reference report by the training-label pipeline (Methods). $^{\circ}$Not significantly different from Ossa; $^{\ddagger}$significantly higher than Ossa (paired bootstrap 95% CI of the difference; SNUH by patient, Boramae by study); all other differences favor Ossa. Bold: best value of each measure. Finding labels were extracted using the DeepSeek-V4.1-Flash-based pipeline described in Methods.

| | SNUH internal test set (1,000) | | Boramae expert set (209) | |
|---|---|---|---|---|
| Model | micro F1 | macro F1 | micro F1 | macro F1 |
| Qwen3.5-4B (base) | 0.473 | 0.217 | 0.367 | 0.217$^{\circ}$ |
| MedGemma-4B | 0.421 | 0.117 | 0.300 | 0.179 |
| MedGemma-1.5-4B | 0.414 | 0.109 | 0.275 | 0.153 |
| Lingshu-7B | 0.419 | 0.138 | 0.234 | 0.148 |
| Qwen3-VL-8B | 0.443 | 0.128 | 0.226 | 0.107 |
| mvl-rrg-1.0 | 0.379 | 0.148 | 0.133 | 0.088 |
| MedGemma-27B | 0.406 | 0.144 | 0.219 | 0.146 |
| Qwen3.8-27B | 0.454 | 0.216 | 0.331 | 0.220$^{\circ}$ |
| Gemma-4-31B | 0.412 | 0.219 | 0.355 | 0.238$^{\circ}$ |
| Qwen3-VL-32B | 0.470 | 0.219 | 0.269 | 0.143 |
| Lingshu-32B | 0.423 | 0.188 | 0.259 | 0.205$^{\circ}$ |
| Qwen3.6-35B-A3B | 0.493 | 0.242 | 0.338 | 0.228$^{\circ}$ |
| GLM-5.3-Flash | 0.450 | 0.275 | 0.425$^{\circ}$ | **0.349**$^{\ddagger}$ |
| Ossa | **0.611** | **0.357** | **0.446** | 0.246 |

# SUPPLEMENTARY APPENDIX

## Appendix A. Prompts

**Table A1.** Prompts. Binary questions: user turn “Radiographs of the {region}.”, then “Image i:” with each image, then the question and “Answer yes or no.”; the assistant turn is prefilled with “Answer:”.

| Task | Test sets | Question (verbatim) |
| --- | --- | --- |
| Ten findings | SNUH, Boramae, MURA, FracAtlas, knee | Is there a fracture / orthopedic hardware / degenerative change (osteoarthritis) / a focal bone lesion / diffuse osteopenia / a soft tissue or tendon calcification / malalignment / a joint effusion / a joint subluxation / a joint dislocation in this examination? |
| SNUH spine findings | SNUH (spine) | Is there a spinal fracture or vertebral compression deformity / spondylolisthesis or retrolisthesis / a pars interarticularis defect (spondylolysis) / scoliosis / abnormal sagittal alignment (loss of lordosis or hyperkyphosis) / ligamentous ossification (OPLL or DISH) / degenerative spondylosis / a focal bone lesion / diffuse osteopenia / postoperative change or spinal hardware in this examination? |
| VinDr-SpineXR findings | VinDr-SpineXR | Is there osteophytes / disc space narrowing / spondylolisthesis / a vertebral collapse (compression fracture) / a surgical implant / foraminal stenosis in this examination? |
| Box-prompted fracture | CAUH | Look at the red box on this hip radiograph. Is there a fracture inside the red box? Is the fracture inside the red box an intertrochanteric fracture (rather than a femoral neck fracture)? Is the femoral neck fracture inside the red box displaced (rather than valgus-impacted)? |
| Knee grade | Knee | What is the Kellgren-Lawrence grade of this knee radiograph? Options: A. KL 0 (normal) B. KL 1 (doubtful) C. KL 2 (mild) D. KL 3 (moderate) E. KL 4 (severe) Answer with the letter only. (Free text) Grade the osteoarthritis of the {left/right} knee on the Kellgren-Lawrence scale. |
| Grounding | CAUH, FracAtlas, VinDr-SpineXR | Draw a bounding box around the fracture on this radiograph. Answer with [x0, y0, x1, y1] in 0-1000 image coordinates. Locate every {finding} in this image. Answer with a JSON list of boxes with labels; answer [] if there is none. |
| Fractured bone | SNUH | This examination shows a fracture. Which bone is fractured? Answer with the name of the bone only. |
| Side | SNUBH | Which side is the hip fracture on? Answer with one word: left or right. |
| Report | SNUH, Boramae | Comparators: Write the findings and impression of a radiology report for these radiographs. Ossa: First list each finding as present or absent, then describe the radiographic findings of this examination. |

# Appendix B. Image credits

Fig. 2: (a, d3) CT-derived images from the TotalSegmentator dataset v2.0.1 (doi:10.5281/zenodo.10047292), CC BY 4.0; (d4) case courtesy of Nicoletti D., Radiopaedia.org, rID 93458[49], reproduced with permission; (d5) Vellingiri et al.[50], CC BY 4.0.

# Appendix C. Label notes and data generation

**Table A2.** Finding definitions used for labels and questions.

| *Appendicular regions* | | *Spine* | |
| --- | --- | --- | --- |
| Fracture | Any fracture line or fragment, acute or old | Fracture | Vertebral compression or burst deformity, odontoid or posterior-element fracture, acute or old |
| Hardware | Orthopedic hardware, prosthesis, cast or splint | Postoperative change | Fusion hardware, disc replacement, vertebroplasty cement, laminectomy |
| Degeneration | Degenerative change or osteoarthritis | Degeneration | Disc space narrowing, osteophytes, facet arthropathy, endplate sclerosis |
| Bone lesion | Focal bone lesion: tumor, lytic or sclerotic lesion | Bone lesion | Focal bone lesion: metastasis, tumor, lytic or sclerotic lesion |
| Osteopenia | Diffuse decrease in bone density | Osteopenia | Diffuse decrease in bone density |
| Calcification | Soft-tissue or tendon calcification | Ligament ossification | OPLL, ossified ligamentum flavum, DISH |
| Malalignment | Malalignment, angulation or deformity | Sagittal alignment | Straightening, loss of lordosis, hyperkyphosis |
| Effusion | Joint effusion or hemarthrosis | Scoliosis | Coronal curvature |
| Subluxation | Partial loss of joint congruity | Listhesis | Anterolisthesis or retrolisthesis |
| Dislocation | Complete loss of joint congruity (not fracture displacement) | Spondylolysis | Pars interarticularis defect |

**Table A3.** Labels, question generation and checks by source. Pairs: question-answer pairs in the training mixture (share of 2,359,357).

| Source | Labels and questions | Checks | Pairs |
| --- | --- | --- | --- |
| SNUH | Ten-finding labels by fixed rules on finding records structured by DeepSeek-V4.1-Flash (2014–2023 training data, including fracture status and lesions), per reading session (patient, date, report) with all views; spine labels (60,000 pairs), structured descriptions, rationales and localization text by DeepSeek-V4.1-Flash; other questions from templates | Body-part (20 parts, accuracy 97.4%) and view classifiers (79 views, 96.6%); DeepSeek-V4.1-Flash review of 8,030 fracture-positive sessions; 299 knee examinations with a fracture judged not visible removed | 1,538,567 (65.2%) |
| SNUBH hip cohort, training half | Cohort fracture labels, subtypes and boxes; templates | Split by the patient identifier in the image names | 16,887 (0.7%) |
| Public datasets | VinDr-SpineXR training split[12], MRKR[39], RAM-H1200[51], RAM-W600[52], BTXRD[53], SpineBench[54] (CSXA[55], BUU-LSPINE[38] and VinDr-SpineXR images), a digital knee radiograph set[40], BoneFract[56], a spondylolisthesis landmark set[57], HBFMID[58], a sagittal pelvis set and smaller Kaggle collections (heel, pes planus, hip-implant loosening, bone break and fracture type). Dataset labels, masks and boxes converted by templates, without LLM rewriting, except knee-registry fracture and tumor labels (labels and registry KL grades generated by DeepSeek-V4.1-Flash) and body-part answers of small fracture sets (DeepSeek-V4.1-Flash); includes 229 pediatric pairs (BUU-LSPINE) | Near-duplicate screening against every FracAtlas and MURA validation image (14 training images removed) | 296,783 (12.6%) |
| Radiopaedia cases | Case records and questions written by DeepSeek-V4.1-Flash | Rationales kept only when the final answer was correct | 118,261 (5.0%) |
| Textbooks, literature and case collections | PubMed Central pairs (including PMC-OA[59] and MedThinkVQA[60] figures) mostly written from captions by DeepSeek-V4.1-Flash; textbook and other records by DeepSeek-V4.1-Flash (14,272 teaching-text pairs by DeepSeek-V4.1-Flash; text of two books read by DeepSeek-V4.1-Flash); KL grades of 484 PubMed Central knee figures transcribed from captions by the authors’ coding assistant (Claude) | Pediatric images, cases and text excluded | 254,947 (10.8%) |
| CT-derived radiographs | TotalSegmentator[45] (66,417 pairs) and lower-limb VSD[61,62] (26,966 pairs) CT masks projected with the CT; templates | – | 93,383 (4.0%) |
| Text-only | Knowledge questions without images | – | 40,529 (1.7%) |
| Across sources: reasoning traces sampled from DeepSeek-V4.1-Flash given only the image and question, by rejection sampling as in OctoMed[46]; boxes for hip findings proposed by three open VLMs (Qwen3-VL-8B, Qwen3-VL-32B and DeepSeek-V4.1-Flash) | | Traces kept only if the answer matched the label and checked against the report (48,715 traces for 34,383 SNUH questions); boxes kept after DeepSeek-V4.1-Flash review (4,485 of 5,240 hip radiographs) | – |

# Appendix D. All open comparators

**Table A4.** AUROC×100 of all models on the SNUH internal test set (positives in parentheses). (a) Ten findings of the eight appendicular regions (3,502 patients); Avg, mean of ten findings; †, fewer than 100 positives. (b) Ten spine findings (1,818 patients, 2,000 cases), Ossa and the ten open models evaluated on the spine. Bold, best. In (a), parentheses below Ossa’s finding-level estimates show 95% CIs on the same AUROC×100 scale, obtained by patient-level bootstrap resampling (500 resamples). For Ossa in (b), the displayed mean of 76.8 is the reported single-run result; the mean over three training seeds was 77.0 (95% CI 75.4–78.5). This CI refers to the three-seed mean, not to the single-run estimate.

*(a) Appendicular regions*

| Model | Fx | HW | Deg | Lesion | Osteop | Calc | Align | Effus† | Sublux† | Disloc† | Avg |
|---|---|---|---|---|---|---|---|---|---|---|---|
| | (550) | (1,424) | (837) | (211) | (350) | (133) | (173) | (58) | (37) | (21) | |
| *Open models, zero-shot (<10B)* | | | | | | | | | | | |
| Qwen3.5-4B (base) | 76.7 | 92.3 | 69.5 | 78.2 | 63.3 | 71.0 | 52.1 | 72.8 | 66.1 | 62.2 | 70.4 |
| Gemma-4-E2B | 54.0 | 91.1 | 47.9 | 50.2 | 49.7 | 39.7 | 37.6 | 61.4 | 47.3 | 59.7 | 53.9 |
| Gemma-4-E4B | 71.8 | 90.4 | 70.9 | 73.6 | 65.0 | 67.1 | 39.0 | 65.8 | 59.2 | 59.2 | 66.2 |
| MedGemma-4B | 67.1 | 88.5 | 71.4 | 69.4 | 58.4 | 66.2 | 53.4 | 44.9 | 52.2 | 68.2 | 64.0 |
| MedGemma-1.5-4B | 73.4 | 90.9 | 65.6 | 72.6 | 66.1 | 64.6 | 44.2 | 61.4 | 55.9 | 58.4 | 65.3 |
| Lingshu-7B | 62.5 | 92.1 | 76.0 | 72.7 | 72.4 | 62.6 | 56.7 | 40.6 | 61.4 | 55.1 | 65.2 |
| Qwen3-VL-8B | 70.2 | 90.5 | 62.3 | 74.7 | 62.6 | 56.6 | 55.1 | 45.0 | 65.5 | 65.0 | 64.8 |
| OctoMed-4B | 66.1 | 89.8 | 63.1 | 74.0 | 56.2 | 59.4 | 55.0 | 58.0 | 61.6 | 60.9 | 64.4 |
| OctoMed-7B | 68.1 | 91.2 | 76.8 | 78.4 | 58.1 | 68.7 | 62.9 | 77.8 | 60.8 | 66.8 | 71.0 |
| OctoMed-8B | 65.9 | 91.9 | 58.6 | 65.5 | 61.8 | 56.0 | 55.4 | 39.8 | 63.5 | 58.2 | 61.7 |
| Hulu-Med-4B | 59.5 | 91.0 | 49.5 | 68.3 | 61.5 | 61.0 | 44.9 | 25.6 | 62.3 | 68.5 | 59.2 |
| Hulu-Med-7B | 63.7 | 92.0 | 60.4 | 78.2 | 60.5 | 69.7 | 42.9 | 58.8 | 69.2 | 61.1 | 65.6 |
| *Open models, zero-shot (≥10B)* | | | | | | | | | | | |
| Gemma-4-12B | 74.7 | 92.1 | 63.6 | 79.8 | 59.3 | 57.8 | 44.8 | 80.7 | 56.4 | 68.8 | 67.8 |
| MedGemma-27B | 62.5 | 91.9 | 62.1 | 76.2 | 63.5 | 53.5 | 43.3 | 48.8 | 57.6 | 61.1 | 62.1 |
| Gemma-4-31B | 71.7 | 93.2 | 65.7 | 80.4 | 61.0 | 62.7 | 45.6 | 76.9 | 65.2 | 62.3 | 68.5 |
| Lingshu-32B | 62.3 | 91.7 | 70.9 | 73.2 | 65.6 | 63.9 | 73.0 | 54.0 | 57.5 | 61.7 | 67.4 |
| Qwen3-VL-32B | 73.0 | 92.7 | 76.6 | 72.8 | 49.6 | 64.8 | 60.0 | 79.0 | 68.4 | 66.7 | 70.4 |
| RadFM | 46.1 | 59.2 | 60.1 | 64.1 | 54.5 | 59.1 | 27.1 | 48.7 | 37.8 | 66.0 | 52.3 |
| OctoMed-32B | 70.8 | 92.6 | 67.9 | 78.8 | 52.9 | 63.7 | 45.7 | 64.4 | 68.5 | 56.0 | 66.1 |
| Hulu-Med-32B | 66.5 | 92.4 | 67.1 | 80.3 | 64.3 | 67.4 | 56.3 | 39.4 | 72.2 | 52.9 | 65.9 |
| Qwen3.8-27B | 72.8 | 92.2 | 69.4 | 78.7 | 56.7 | 69.2 | 49.7 | 64.8 | 69.6 | 65.8 | 68.9 |
| Qwen3.6-35B-A3B | 73.8 | 92.1 | 65.1 | 78.2 | 63.7 | 64.5 | 61.8 | 79.3 | 68.5 | 62.1 | 70.9 |
| Qwen3.8-Flash-Next | 75.2 | 92.0 | 73.0 | 78.3 | 59.5 | 68.0 | 70.5 | 74.8 | 75.0 | 67.1 | 73.3 |
| GLM-5.3-Flash | 76.6 | 93.0 | 76.6 | 79.0 | 69.8 | 66.2 | 64.4 | 88.1 | 76.9 | 68.2 | 75.9 |
| *Ours* | | | | | | | | | | | |
| Ossa (4B) | **92.5** | **95.8** | **92.6** | **92.6** | **84.3** | **82.9** | **81.9** | **91.6** | **86.0** | **82.4** | **88.3** |
| | (91.2–93.7) | (95.2–96.4) | (91.6–93.7) | (90.5–94.6) | (82.3–86.1) | (79.3–86.4) | (79.0–84.5) | (88.6–94.2) | (78.7–91.3) | (70.0–92.3) | |

*(b) Spine*

| Model | Fx | Listh | Spondyl† | Scol | Sagit | LigOss† | Deg | Lesion† | Osteop | Postop | Mean (95% CI) |
|---|---|---|---|---|---|---|---|---|---|---|---|
| | (184) | (615) | (35) | (324) | (473) | (51) | (1,249) | (34) | (499) | (548) | |
| Ossa (4B) | **80.9** | **75.1** | **77.2** | **79.4** | **68.1** | **73.7** | **71.4** | 72.2 | **77.5** | **92.8** | **76.8** |
| GLM-5.3-Flash | 75.0 | 69.6 | 62.8 | 79.2 | 58.4 | 70.1 | 62.5 | **72.4** | 71.7 | 92.3 | 71.4 (69.7–73.1) |
| Qwen3.8-Flash-Next | 69.5 | 67.3 | 64.2 | 74.7 | 56.3 | 64.1 | 63.3 | 70.1 | 61.7 | 90.6 | 68.2 (66.5–69.7) |
| Gemma-4-31B | 69.6 | 65.8 | 70.7 | 76.7 | 53.0 | 65.5 | 58.6 | 58.6 | 66.1 | 90.4 | 67.5 (65.9–69.0) |
| Qwen3.8-27B | 68.3 | 63.3 | 64.9 | 74.2 | 50.5 | 57.1 | 61.2 | 72.1 | 64.3 | 92.1 | 66.8 (65.4–68.4) |
| Qwen3.5-4B (base) | 68.1 | 65.5 | 63.1 | 68.5 | 46.9 | 66.1 | 66.0 | 62.7 | 57.2 | 91.1 | 65.5 (63.9–67.2) |
| MedGemma-27B | 63.0 | 67.8 | 66.8 | 67.4 | 57.6 | 59.6 | 61.6 | 54.7 | 57.0 | 85.4 | 64.1 (62.8–65.7) |
| Qwen3-VL-32B | 67.2 | 61.9 | 63.7 | 57.5 | 51.7 | 60.1 | 63.3 | 58.1 | 61.6 | 89.1 | 63.4 (62.3–64.8) |
| OctoMed-7B | 64.5 | 65.2 | 61.9 | 62.0 | 52.4 | 59.3 | 63.4 | 51.8 | 60.7 | 88.3 | 63.0 (61.3–64.5) |
| Hulu-Med-32B | 70.7 | 57.9 | 58.2 | 69.0 | 48.9 | 58.4 | 61.1 | 50.1 | 55.5 | 87.7 | 61.7 (60.1–63.3) |
| Lingshu-32B | 63.2 | 51.7 | 37.4 | 53.7 | 51.9 | 56.9 | 63.2 | 43.7 | 55.2 | 87.3 | 56.4 (54.5–58.6) |

**Table A5.** Knee Kellgren–Lawrence grading of all models on 1,656 test knees (multiple choice, grades 0–4; Ossa also with a free-text question). Accuracy, accuracy within one grade and quadratic weighted kappa (QWK); unparsable answers count as wrong. Bold: best.

| Model | Accuracy | Within one grade | QWK |
| --- | --- | --- | --- |
| Ossa | 0.487 | 0.795 | 0.562 |
| Ossa (free text) | **0.541** | **0.819** | **0.636** |
| Qwen3.5-4B (base)[a] | 0.248 | 0.698 | 0.287 |
| Gemma-4-E2B[c] | 0.166 | 0.474 | 0.016 |
| Gemma-4-E4B | 0.321 | 0.614 | 0.073 |
| MedGemma-4B | 0.270 | 0.588 | 0.035 |
| MedGemma-1.5-4B | 0.173 | 0.509 | 0.092 |
| Lingshu-7B | 0.411 | 0.614 | 0.136 |
| Qwen3-VL-8B | 0.246 | 0.586 | 0.097 |
| OctoMed-4B[c] | 0.326 | 0.598 | 0.247 |
| OctoMed-7B[c] | 0.294 | 0.597 | 0.195 |
| OctoMed-8B | 0.402 | 0.679 | 0.278 |
| Hulu-Med-4B | 0.186 | 0.536 | 0.111 |
| Hulu-Med-7B | 0.282 | 0.603 | 0.077 |
| Gemma-4-12B | 0.325 | 0.614 | 0.320 |
| MedGemma-27B | 0.387 | 0.569 | 0.010 |
| Gemma-4-31B | 0.301 | 0.662 | 0.290 |
| Lingshu-32B | 0.386 | 0.566 | 0.011 |
| Qwen3-VL-32B | 0.291 | 0.606 | 0.067 |
| RadFM | 0.029 | 0.147 | 0.001 |
| OctoMed-32B | 0.257 | 0.591 | 0.207 |
| Hulu-Med-32B | 0.355 | 0.623 | 0.316 |
| Qwen3.8-27B[c] | 0.114 | 0.334 | 0.060 |
| Qwen3.6-35B-A3B[c] | 0.415 | 0.672 | 0.437 |
| Qwen3.8-Flash-Next[c] | 0.321 | 0.638 | 0.318 |
| GLM-5.3-Flash[c] | 0.298 | 0.623 | 0.288 |

[a]Thinking disabled.

[c]Reasoning models, answered with up to 1,024 tokens (others 96).

## Appendix E. Model size and training length

The same recipe applied to Qwen3.5-9B, and the 4B recipe trained for three epochs, did not improve mean AUROC across the other evaluation tasks (Table A6).

**Table A6.** Model size and training length (AUROC). SNUH, mean of ten findings; Other sets, unweighted mean of ten tasks of Table 2: SNUBH fracture; Boramae fracture and any abnormality; FracAtlas fracture; MURA abnormality; knee KL≥2; and four VinDr-SpineXR findings. Values were obtained in a separate evaluation run, so the base-model values differ slightly (by up to 0.003) from Table 2. Ossa-9B, the same recipe on Qwen3.5-9B; three epochs, the same recipe trained three times longer.

| Model | SNUH (10) | Other sets (10) | FracAtlas fx | MURA abn. | Boramae abn. |
| --- | --- | --- | --- | --- | --- |
| Ossa (Qwen3.5-4B; seed 0, reported) | 0.883 | 0.852 | 0.852 | 0.794 | 0.790 |
| same recipe, seed 1 | 0.881 | 0.851 | 0.867 | 0.776 | 0.765 |
| same recipe, seed 2 | 0.879 | 0.854 | 0.841 | 0.797 | 0.789 |
| Ossa-9B (Qwen3.5-9B) | 0.883 | 0.847 | 0.840 | 0.772 | 0.742 |
| 4B recipe, three-epoch run: epoch 1 | 0.873 | 0.854 | 0.892 | 0.818 | 0.767 |
| epoch 2 | 0.891 | 0.847 | 0.853 | 0.779 | 0.709 |
| epoch 3 | 0.877 | 0.835 | 0.869 | 0.726 | 0.680 |
| Qwen3.5-4B (base), zero-shot | 0.706 | 0.722 | 0.794 | 0.798 | 0.724 |

## Appendix F. Training-data ablation

We examined the contribution of individual data sources and question types using one-quarter of the training steps of the full run. Removing institutional data reduced SNUH discrimination and report F1, whereas removing public datasets reduced performance on public benchmarks and knee grading. Removing literature figures consistently improved FracAtlas AUROC across three seeds (Table A7).

Table A7 averages the seeds of each data-source run and Table A8 gives the first seed of each question-type run; nine of the thirteen runs were repeated with a second seed and three of these with a third, and the individual seeds are given here. Removing the institutional data lowered SNUH discrimination (−0.114; second seed −0.118) and report F1 (−0.128), and removing the public datasets lowered FracAtlas, knee and VinDr discrimination (−0.043 to −0.045; second seed −0.025 to −0.046) and KL grading ($\kappa$ −0.358). Removing literature figures raised FracAtlas discrimination in all three seeds (+0.034, +0.061 and +0.040). Among question types, removing grading, classification and diagnosis questions lowered SNUBH (−0.057), CAUH (−0.047) and knee (−0.031) discrimination, in the same direction in a second seed, and KL grading ($\kappa$ −0.073); this type also held 14,794 of the 16,887 SNUBH pairs. Removing reasoning traces and rationales lowered MURA abnormality discrimination (−0.025; second seed −0.023; MURA is not in Table A8), and removing report questions lowered report F1 by 0.049 (one seed). Three large first-seed changes in FracAtlas did not reproduce in a second seed: +0.031 without Radiopaedia cases (second seed −0.006), −0.076 without the lettered-option format (−0.002) and −0.053 without reasoning traces (−0.012). Seed variation is a descriptive bound, not a significance test.

**Table A7. Training-data ablation.** Changes relative to the full training mixture, averaged across seeds. The public and literature datasets differ from Table A3 by 55 reassigned pairs. Seed variation denotes the larger of the range across three full-training seeds and the difference between two reference seeds. Bold indicates changes at least as large as this descriptive bound. Reference values are from the first seed.

| Removed source | Pairs | Seeds | SNUH | SNUBH | CAUH | FracAtlas | Knee | VinDr | KL $\kappa$ | Report F1 |
|---|---|---|---|---|---|---|---|---|---|---|
| *Full mixture (reference value)* | 2,359,357 | 2 | 0.873 | 0.840 | 0.981 | 0.806 | 0.891 | 0.839 | 0.642 | 0.614 |
| Institutional (SNUH) data | 1,538,567 | 2 | **−0.116** | −0.001 | **−0.022** | −0.005 | −0.011 | **+0.012** | −0.047 | **−0.128** |

| Removed source | Pairs | Seeds | SNUH | SNUBH | CAUH | FracAtlas | Knee | VinDr | KL κ | Report F1 |
|---|---|---|---|---|---|---|---|---|---|---|
| Public datasets | 296,728 | 2 | 0.000 | +0.004 | −0.020 | **−0.034** | **−0.046** | **−0.045** | **−0.358** | −0.011 |
| Textbooks, literature and case collections | 255,002 | 3 | **−0.006** | **+0.012** | −0.019 | **+0.045** | −0.004 | **+0.007** | +0.024 | −0.015 |
| Radiopaedia cases | 118,261 | 3 | −0.002 | **+0.010** | −0.016 | +0.003 | −0.008 | +0.004 | −0.002 | −0.017 |
| CT projections (DRR) | 93,383 | 3 | −0.003 | +0.004 | −0.012 | −0.003 | −0.010 | +0.001 | −0.035 | −0.019 |
| *Seed variation* | | | 0.005 | 0.010 | 0.021 | 0.026 | 0.016 | 0.004 | 0.062 | 0.026 |

**Table A8. Question-type ablation.** Changes relative to the full training mixture using one-quarter of the training steps of the full run. Values are from the first seed, with absolute performance shown in the reference row. Pair counts follow the ablation-specific definitions and may differ from Table A3 and Fig. 2c. Seed variation and bold formatting follow Table A7.

| Removed question type | Pairs | SNUH | SNUBH | CAUH | FracAtlas | Knee | VinDr | KL κ | Report F1 |
|---|---|---|---|---|---|---|---|---|---|
| *Full mixture (reference value)* | 2,359,357 | 0.873 | 0.840 | 0.981 | 0.806 | 0.891 | 0.839 | 0.642 | 0.614 |
| Grading, classification and diagnosis | 154,998 | −0.001 | **−0.057** | **−0.047** | −0.017 | **−0.031** | +0.001 | **−0.073** | −0.001 |
| Lettered-option format (any type) | 558,418 | −0.001 | **−0.016** | −0.014 | **−0.076** | −0.003 | **+0.013** | −0.015 | −0.020 |
| Localization | 264,758 | −0.003 | −0.005 | −0.002 | −0.004 | −0.016 | **−0.006** | +0.001 | **−0.027** |
| Reasoning traces and rationales | 209,558 | −0.001 | +0.002 | −0.006 | **−0.053** | +0.001 | +0.002 | +0.003 | −0.007 |
| Reports | 174,637 | −0.003 | +0.007 | −0.007 | −0.015 | −0.008 | +0.001 | +0.001 | **−0.049** |
| View, body part and adequacy | 148,156 | −0.004 | **+0.012** | −0.012 | −0.010 | −0.016 | 0.000 | +0.031 | −0.022 |
| Anatomy from CT and segmentation masks | 159,511 | +0.001 | +0.001 | **−0.026** | +0.015 | −0.006 | **+0.008** | +0.033 | −0.019 |
| Text-only knowledge | 43,600 | **−0.005** | +0.008 | −0.014 | −0.005 | +0.003 | **+0.008** | +0.006 | **−0.029** |
| *Seed variation* | | 0.005 | 0.010 | 0.021 | 0.026 | 0.016 | 0.004 | 0.062 | 0.026 |

## Appendix G. Reports of ten models

Figures A1–A6 show six SNUH test cases, each with all radiographs given to the models, the reference report and the reports of Ossa and nine open models; the lines under each model name mark agreement with the reference findings. The reference reports shown were cleaned in the same way as the reports used for training.

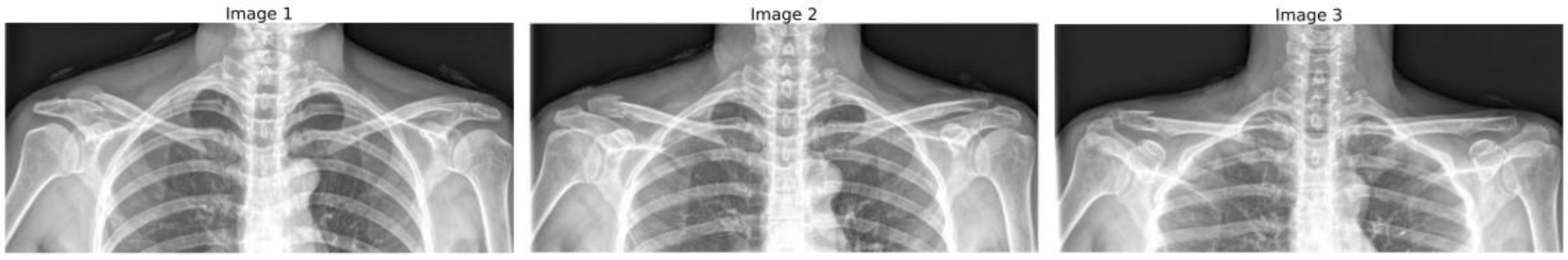

**Reference report (cleaned):** Right distal clavicle fracture.

**Ossa (4B)**
**✓ fracture**
A fracture of the right distal clavicle is identified.

**Qwen3.5-4B (base)**
**✓ fracture**
Findings: The images provided are a series of anteroposterior (AP) radiographs of the chest and shoulders, likely obtained in different positions or with varying exposure settings. * Bony Structures: There is a significant fracture involving the distal third of the right clavicle. The fracture line is oblique, extending from ...

**MedGemma-1.5 (4B)**
**✗ missed fracture**
FINDINGS: The chest radiograph demonstrates the lungs to be clear without focal consolidation, pleural effusion, or pneumothorax. The heart size is normal. The mediastinal contours are unremarkable. The visualized osseous structures are intact. IMPRESSION: No acute cardiopulmonary process.

**MedGemma (27B)**
**✗ missed fracture**
Okay, let's analyze the provided shoulder radiographs (AP views) and formulate a radiology report. Findings: * Bones: The bony structures of the shoulders, clavicles, ribs, and upper thoracic spine appear intact. No acute fractures are identified. * Joints: The glenohumeral joints (shoulder joints) show no evidence of ...

**Lingshu (32B)**
**✗ missed fracture**
Findings: The provided images are anteroposterior (AP) radiographs of the shoulders, including the clavicles, scapulae, proximal humeri, and upper ribs. The bony structures appear intact with no evidence of fractures or dislocations. The joint spaces are well-preserved, indicating no significant degenerative changes. The ...

**Gemma-4 (31B)**
**✓ fracture**
These images are X-rays of the chest and shoulders. Findings: * Right Shoulder: There is a complete, displaced fracture of the distal (outer) third of the right clavicle. The medial fragment is displaced superiorly. * Left Shoulder: The left clavicle and glenohumeral joint appear intact. * Chest/Spine: The visualized portions ...

**Qwen3.8 (27B)**
**✓ fracture**
Based on the provided radiographs, here is a structured radiology report including findings and an impression. Examination: Radiographs of the Shoulder (AP view) Findings: * Bilateral Clavicles: There are acute, displaced fractures involving the mid-shafts of both the right and left clavicles. The fracture lines are oblique ...

**Qwen3-VL (32B)**
**✗ missed fracture**
Radiology Report Study: Chest Radiograph (Posteroanterior View) – Shoulder Series Images: 3 images provided, showing bilateral shoulder regions with thoracic spine and rib cage. --- Findings: 1. Bony Structures: - The bony architecture of the shoulders, including the clavicles, scapulae, humeral heads, and proximal humeri, is ...

**Qwen3.6-A3B (35B)**
**✓ fracture**
Based on the provided radiographic images, here is the findings and impression section for a radiology report. Findings: There is a comminuted fracture of the distal third of the right clavicle. The fracture demonstrates significant displacement with superior migration of the proximal fragment due to the pull of the ...

**GLM-5.3-Flash (321B)**
**✓ fracture**
Radiology Report Findings Clavicles: There is a complete, displaced fracture through the mid-third (middle third) of the right clavicle with superior displacement of the medial fragment and inferior displacement of the lateral fragment, resulting in significant overriding/shortening at the fracture site. The fracture appears ...

**Figure A1. Shoulder fracture case.** Reports of Ossa and nine open models. Five of the nine open models also reported the fracture.

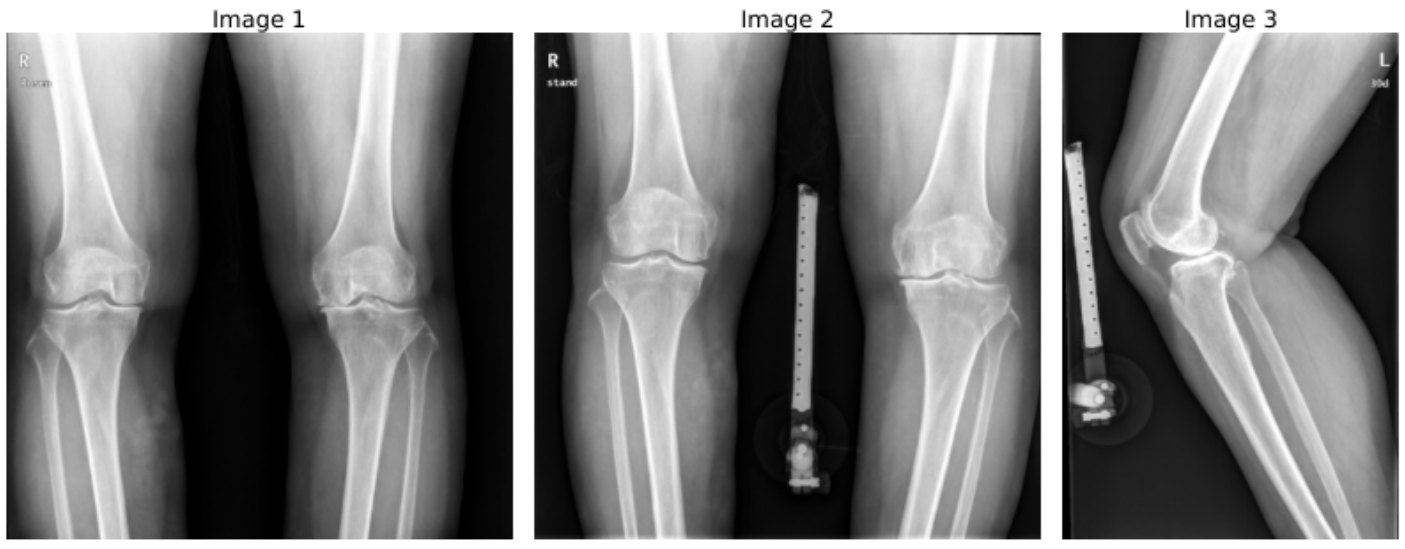

**Reference report (cleaned):** Severe OA with genu varus deformity, left knee Moderate OA, right knee

**Ossa (4B)**

**✓ malalignment, degenerative change**

Severe osteoarthritis is present in both knees. Varus angulation is noted in the left knee.

**Qwen3.5-4B (base)**

**✓ degenerative change**
**✗ missed malalignment**
**+ added hardware**

Radiological Findings: The images provided are anteroposterior (AP) and lateral radiographs of both knees. A specialized external fixation device, consistent with a circular frame or similar orthopedic apparatus, is visualized overlying the soft tissues between the knees on the AP views and along the lateral aspect of the left ...

**MedGemma-1.5 (4B)**

**✓ degenerative change**
**✗ missed malalignment**
**+ added hardware**

FINDINGS: The radiographs demonstrate bilateral knee views. There is evidence of prior right total knee arthroplasty. The left knee shows no evidence of acute fracture or dislocation. There is mild degenerative change in the left knee joint. IMPRESSION: 1. Right total knee arthroplasty. 2. No evidence of acute fracture or ...

**MedGemma (27B)**

**✓ degenerative change**
**✗ missed malalignment**

Okay, let's analyze the provided knee radiographs (AP, Lateral, and Merchant/Sunrise views) and formulate a radiology report. Findings: * General: The radiographs show the bones of both knees (femur, tibia, fibula, patella). The alignment appears generally normal in the AP and lateral views. * Patellofemoral Joint: * AP View: ...

**Lingshu (32B)**

**✓ degenerative change**
**✗ missed malalignment**

Findings: The lateral view is of the left knee.The bones are aligned normally.There is no fracture or joint effusion.Mild tricompartmental osteophytes and sclerosis are seen, consistent with mild-to-moderate osteoarthritis. Impression: Mild-to-moderate tricompartmental osteoarthritis. No evidence of fracture.

**Gemma-4 (31B)**

**✓ malalignment, degenerative change**

These images are radiographs of both knees in frontal (AP) and lateral views. Findings: * Joint Spaces: There is bilateral, symmetric narrowing of the medial femorotibial joint spaces. The lateral compartments are relatively preserved. * Bone Morphology: Subchondral sclerosis and small osteophyte formation are noted along the ...

**Qwen3.8 (27B)**

**✓ malalignment, degenerative change**
**+ added hardware**

Findings: This is a three-view series of the left knee, including anteroposterior (AP) views in supine and standing positions, as well as a lateral view. The images are accompanied by an external mechanical alignment guide placed alongside the leg for measurement purposes. * Bones and Joints: There is severe tricompartmental ...

**Qwen3-VL (32B)**

**✓ malalignment**
**✗ missed degenerative change**

Radiology Report Patient: [Name/ID redacted] Exam: Bilateral Knee Radiographs (Standing and Lateral Views) Date: [Insert Date] Technique: Anteroposterior (AP) standing bilateral knee views, lateral view of left knee --- Findings: Image 1 (Bilateral AP Standing View): - The femoral and tibial shafts are aligned with no evidence ...

**Qwen3.6-A3B (35B)**

**✓ malalignment, degenerative change**
**+ added hardware**

Based on the provided radiographic images, here is a draft of the findings and impression for a radiology report. Findings: * Alignment and Positioning: There is significant bilateral genu varum (bow-legged deformity). The alignment appears symmetric between the right and left knees. An external fixation device is present in ...

**GLM-5.3-Flash (321B)**

**✓ malalignment, degenerative change**
**+ added effusion**

Radiology Report Findings Frontal (AP) radiographs of both knees, including a weight-bearing view, and a lateral radiograph of the left knee were obtained. Both Knees (AP and Standing Views) - Joint space narrowing: There is severe, near-complete loss of the medial tibiofemoral joint spaces bilaterally, with relative sparing of ...

**Figure A2. Knee case.** Reports of Ossa and nine open models. Four of the nine open models also reported both findings.

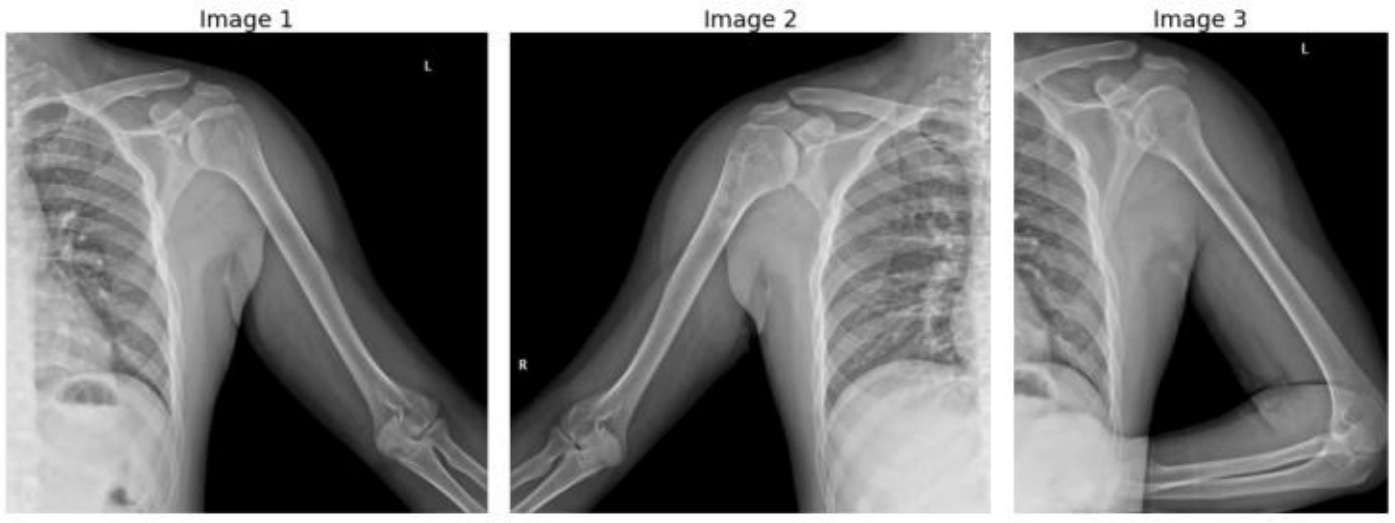

**Reference report (cleaned):**

C.I> Osteochondroma in right tibia. Enchondromatosis. No change of expansile bone lesion in the proximal metaphysis of right humerus. => Enchondroma, more likely.

**Ossa (4B)**

**✓ bone lesion**

Osteolytic lesion in the right proximal humerus.

**Qwen3.5-4B (base)**

**✗ missed bone lesion**

Radiological Findings: The provided images consist of radiographs of the left and right shoulders, including associated views of the upper extremities. * Left Shoulder (Images 1 & 3): The glenohumeral joint is well-aligned with no evidence of dislocation or subluxation. The acromioclavicular (AC) joint appears normal. There is ...

**MedGemma-1.5 (4B)**

**✗ missed bone lesion**

FINDINGS: The left humerus is visualized in multiple views. The left humerus appears normal in alignment and bone density. No fractures or dislocations are identified. The left elbow joint space appears normal. The left shoulder joint appears normal. The left clavicle appears intact. The left scapula appears intact. The left ...

**MedGemma (27B)**

**✗ missed bone lesion**

Okay, let's analyze the provided radiographs of the arm and formulate a radiology report. Radiology Report Patient: (Not specified, assume for demonstration) Date: (Not specified, assume for demonstration) Examination: Radiographs of the Right Arm (AP and Lateral views) Clinical Indication: (Not specified, assume for ...

**Lingshu (32B)**

**✗ missed bone lesion**

Findings: The humeral heads appear to be symmetric in size.The acromial apices are also symmetric.No focal lytic or sclerotic lesions are identified within the proximal humeri or scapulae.There is no evidence of fracture or dislocation. Impression: No acute abnormality identified.

**Gemma-4 (31B)**

**✗ missed bone lesion**

These images are X-rays of the right and left upper extremities. A definitive radiology report requires a full clinical history and comparison with any prior imaging. Findings: * Bones: There is no evidence of an acute fracture or dislocation in either the right or left shoulder, humerus, or elbow joints. The cortical margins ...

**Qwen3.8 (27B)**

**✗ missed bone lesion**

Based on the provided radiographs, here is a structured radiology report including findings and an impression. EXAMINATION: Radiographs of the Left and Right Arms (Shoulder to Elbow) CLINICAL HISTORY: Not provided. FINDINGS: * Left Shoulder and Arm (Images 1 & 3): * The glenohumeral joint is congruent with no evidence of ...

**Qwen3-VL (32B)**

**✗ missed bone lesion**

Radiology Report Exam: Radiographs of the arms (bilateral shoulder and humeral regions, including elbow) Images Reviewed: - Image 1: Left shoulder and upper arm (anteroposterior view) - Image 2: Right shoulder and upper arm (anteroposterior view) - Image 3: Left shoulder and upper arm with elbow flexed (lateral or oblique view) ...

**Qwen3.6-A3B (35B)**

**✗ missed bone lesion**

Based on the provided radiographic images, here is a draft of the findings and impression for a radiology report. Examination: Radiographs of the Left and Right Shoulders/Upper Extremities (AP and Lateral views) Findings: * Bones: The visualized osseous structures of the left and right shoulders, humeri, elbows, and proximal ...

**GLM-5.3-Flash (321B)**

**✗ missed bone lesion**

Radiology Report Examination: Radiographs of the left humerus (AP external rotation, AP internal rotation, and lateral views) Findings: The visualized left humerus demonstrates normal alignment and cortical margins. There is no evidence of acute fracture, dislocation, or focal osseous lesion. Bone mineralization is within ...

**Figure A3. Arm case with an expansile bone lesion of the right proximal humerus (enchondroma more likely).** Reports of Ossa and nine open models. Only Ossa reported the lesion. C.I., clinical information.

Image 1

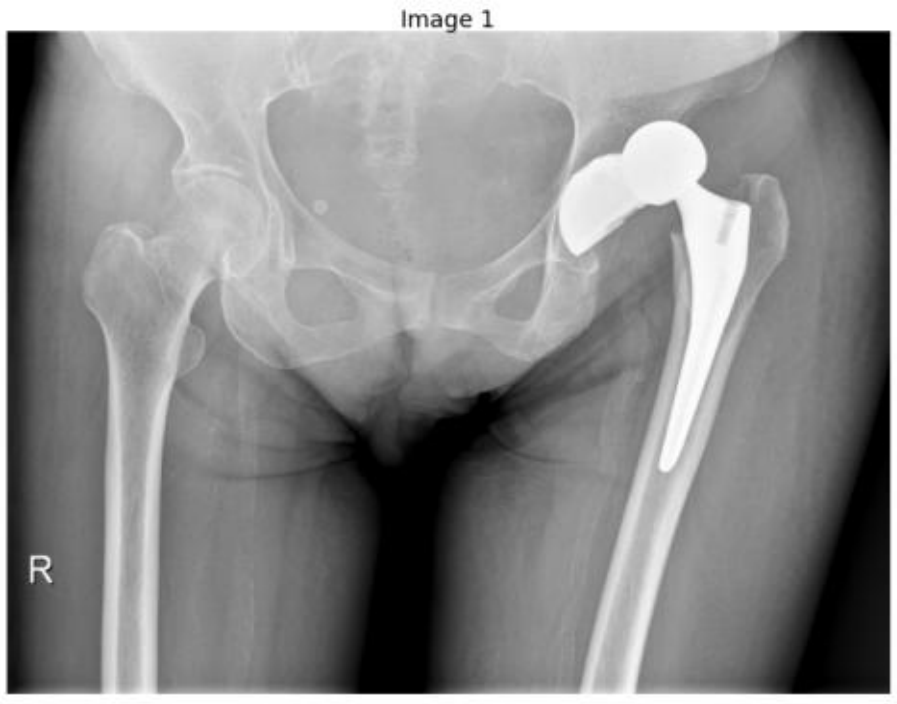

**Reference report (cleaned):**

Posterosuperior dislocation of the left femoral head. Status post left total hip replacement arthroplasty.

**Ossa (4B)**

✓ **hardware**
✓ **dislocation**

Status post left total hip arthroplasty. Dislocation of the left hip joint is identified.

**Qwen3.5-4B (base)**

✓ **hardware**
✗ **missed dislocation (described as normal/no dislocation)**

Findings: There is a left total hip arthroplasty in place. The components include a femoral stem, a femoral head component, and an acetabular cup. The prosthesis appears well-aligned with no evidence of periprosthetic fracture or dislocation. There is no radiolucent line surrounding the components …

**MedGemma-1.5 (4B)**

✓ **hardware**
✗ **missed dislocation (described as normal/no dislocation)**

FINDINGS: The radiograph shows a right hip with a total hip arthroplasty in place. The prosthetic components appear intact and well-positioned. There is no evidence of periprosthetic fracture or loosening. The femoral head component is centered within the acetabulum. The soft tissues are …

**MedGemma (27B)**

✓ **hardware**
✗ **missed dislocation (described as normal/no dislocation)**

Radiology Report Patient: (Not specified in image, assume for report) Date: (Not specified in image, assume for report) Examination: Radiographs of the Hip (AP view) Findings: * Prosthesis: A total hip arthroplasty (THA) is present on the right side. The components appear well-positioned. The …

**Lingshu (32B)**

✓ **hardware**
✗ **missed dislocation (described as normal/no dislocation)**

Findings: The right hip is unremarkable with no evidence of fracture or dislocation. There is a left total hip arthroplasty in place. No evidence of loosening or failure of the hardware. Impression: 1. Unremarkable right hip. 2. Left total hip arthroplasty in place without evidence of loosening or …

**Gemma-4 (31B)**

✓ **hardware**
✗ **missed dislocation (described as normal/no dislocation)**

Findings: * Left Hip: There is a total hip arthroplasty (THA) in place. The prosthetic components, including the acetabular cup and femoral stem, appear well-positioned. There is no evidence of periprosthetic lucency or loosening. No dislocation or fracture is seen. * Right Hip: There is severe …

**Qwen3.8 (27B)**

✓ **hardware**
✗ **missed dislocation (described as normal/no dislocation)**

Findings: * Left Hip: There is a left total hip arthroplasty in situ. The femoral component is well-seated within the femoral canal. The acetabular cup appears well-positioned with no obvious signs of loosening, such as progressive radiolucent lines or subsidence. The femoral head is concentrically …

**Qwen3-VL (32B)**

✓ **hardware**
✗ **missed dislocation (described as normal/no dislocation)**

Radiology Report – Pelvis and Hip Radiograph Findings: - Left Hip: - There is a total hip arthroplasty (THA) in place, consisting of a metallic femoral stem with a modular head and a … - The prosthesis appears well-positioned with appropriate alignment.

**Qwen3.6-A3B (35B)**

✓ **hardware**
✗ **missed dislocation (described as normal/no dislocation)**

Findings: There is a left total hip arthroplasty in place. The femoral component appears well-seated within the medullary canal with no evidence of subsidence or loosening. The acetabular component is well-positioned within the true acetabulum. There are no periprosthetic fractures identified. The …

**GLM-5.3-Flash (321B)**

✓ **hardware**
✓ **dislocation**

Radiograph Report Examination: Pelvis radiograph (AP view) Findings There is a left total hip arthroplasty with dislocation of the femoral head from the acetabular component. The femoral head is displaced superiorly and laterally relative to the acetabular cup, which remains in position within the …

**Figure A4. Pelvis case with dislocation of a left total hip arthroplasty.** Reports of Ossa and nine open models. Only Ossa and GLM-5.3-Flash reported the dislocation.

Image 1

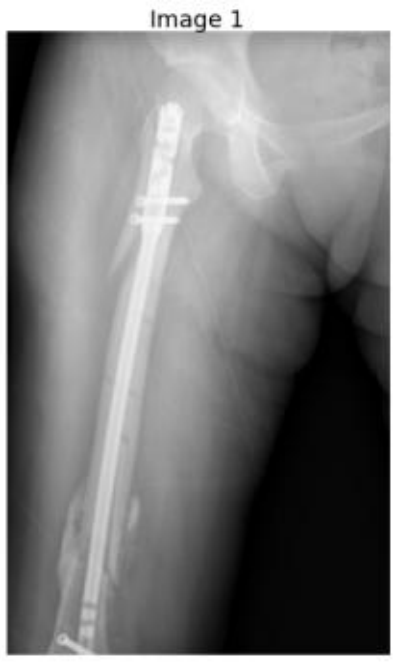

**Reference report (cleaned):**

s/p ORIF for Rt. femur fracture - nonunion state, proximal - partial union with displacement, distal

**Ossa (4B)**

**✓ hardware**

**✗ missed fracture**

Status post intramedullary nailing of the right femur. No unusual postoperative findings are identified.

**Qwen3.5-4B (base)**

**✓ hardware**

**✗ missed fracture**

Findings: There is an intramedullary nail in situ within the right femur, extending from the proximal femoral diaphysis to the distal metaphysis. The construct includes a proximal locking mechanism with two lateral screws and a distal locking screw. The hardware appears intact with no evidence of fracture or loosening. There is ...

**MedGemma-1.5 (4B)**

**✓ hardware, fracture**

**+ added malalignment**

FINDINGS: The radiograph shows a markedly deformed left femur with a long intramedullary rod extending from the proximal shaft to the distal metaphysis. The rod appears intact. There is significant varus deformity of the distal femur, with angulation of the shaft relative to the distal articular surface. There is also evidence ...

**MedGemma (27B)**

**✓ hardware**

**✗ missed fracture**

Okay, let's analyze the provided radiograph of the thigh/lower leg. Findings: * Hardware: An intramedullary rod is present in the proximal femur, indicating prior fixation of a femoral fracture. The rod appears well-positioned within the medullary canal. * Bone Alignment: The overall alignment of the femur appears reasonably ...

**Lingshu (32B)**

**✓ hardware, fracture**

Findings: The radiograph shows a lateral view of the left femur with an intramedullary nail in place, extending from the proximal to the distal femur. The nail is secured with multiple screws at both ends. There is evidence of a fracture in the midshaft region of the femur, which appears to be non-union or delayed union. The ...

**Gemma-4 (31B)**

**✓ hardware, fracture**

This image is a single anteroposterior (AP) radiograph of the right femur. A formal radiology report requires multiple views (e.g., lateral) and clinical history for a complete assessment. Based on the provided image, here are the findings and impression: Findings * Hardware: There is an intramedullary nail spanning the length ...

**Qwen3.8 (27B)**

**✓ hardware, fracture**

Based on the provided radiograph, here are the findings and impression for a radiology report. Examination: Radiograph of the left proximal femur/thigh. Findings: * There is a cephalomedullary nail (intramedullary nail) in situ within the left femur. * The proximal locking screws are intact and appropriately positioned within ...

**Qwen3-VL (32B)**

**✓ hardware, fracture**

Radiology Report Study: Radiographs of the thigh/lower leg (Anteroposterior view) Findings: - The radiograph demonstrates a long bone, consistent with the femur, extending from the proximal femoral region to the distal femoral shaft. - There is a metallic intramedullary rod (IM nail) in place within the medullary canal of the ...

**Qwen3.6-A3B (35B)**

**✓ hardware**

**✗ missed fracture**

Based on the provided radiograph, here is a draft of the findings and impression for a radiology report. Findings: There is an intramedullary nail in situ within the femur, extending from the proximal femur down to the distal metaphysis. The device appears intact with no evidence of hardware failure or loosening. Proximally, ...

**GLM-5.3-Flash (321B)**

**✓ hardware, fracture**

Radiology Report Findings Right Femur, AP View: There is an intramedullary nail in situ within the femoral canal, extending from the greater trochanter/piriformis fossa distally into the distal femoral metadiaphysis. Proximal interlocking screws are visualized traversing the proximal nail, with at least one distal interlocking ...

**Figure A5. Thigh case with intramedullary nailing and fracture nonunion.** Reports of Ossa and nine open models. Ossa reported the hardware but missed the fracture; fractures can be missed when surgical hardware is present.

Image 1 | Image 2

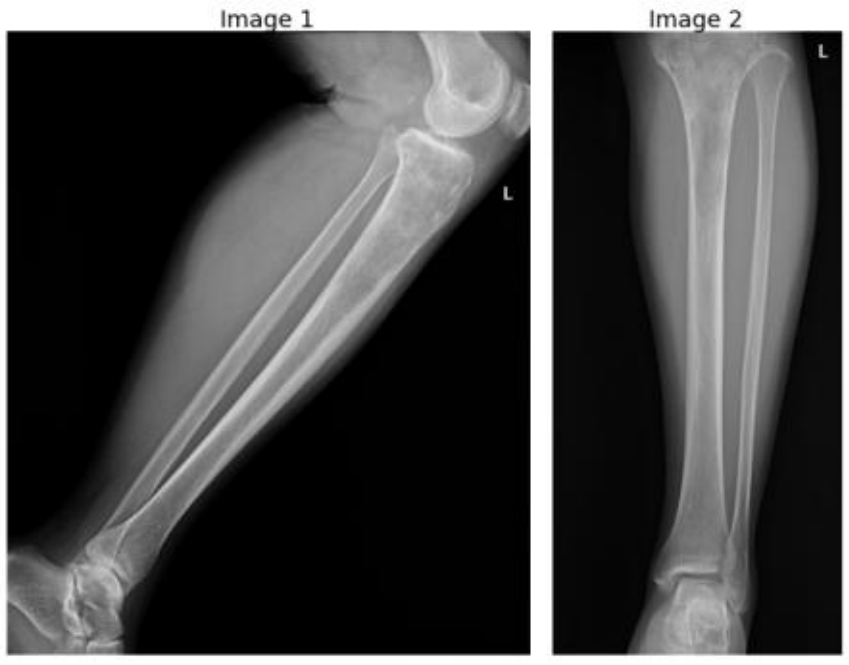

**Reference report (cleaned):**

permeative osteolytic lesion in Lt proximal tibia --> bx proven lymphoma involvement

**Ossa (4B)**

**✓ bone lesion**

Osteolytic lesion in the proximal tibia.

**Qwen3.5-4B (base)**

**✗ missed bone lesion**

Findings: The provided images are radiographs of the left lower extremity, including the knee and ankle joints. The visualized osseous structures demonstrate normal alignment and integrity. There is no evidence of acute fracture or dislocation in the distal femur, proximal tibia, fibula, distal tibia, or proximal fibula. The ...

**MedGemma-1.5 (4B)**

**✗ missed bone lesion**

FINDINGS: The radiograph shows a lateral view of the left lower leg. The bones appear intact without evidence of fracture. There is no significant joint effusion or soft tissue swelling. IMPRESSION: No acute abnormality.

**MedGemma (27B)**

**✗ missed bone lesion**

Okay, let's analyze the provided radiographs of the thigh/lower leg and formulate a radiology report. Radiology Report Patient: (Not specified, assume for demonstration) Date: (Not specified, assume for demonstration) Examination: Radiographs of the Thigh and Lower Leg (AP view) Clinical Indication: (Not specified, assume for ...

**Lingshu (32B)**

**✗ missed bone lesion**

Findings: The bones are intact. There is no fracture or dislocation. There is no bone lesion. Soft tissues are normal. Impression: No acute abnormality.

**Gemma-4 (31B)**

**✗ missed bone lesion**

These radiographs are provided for educational purposes. A definitive medical diagnosis requires a full clinical history, physical examination, and review of the original high-resolution images by a qualified radiologist. Radiology Report Examination: Radiographs of the left lower leg (Lateral and AP views). Findings: * Bones: ...

**Qwen3.8 (27B)**

**✗ missed bone lesion**

Based on the provided radiographs of the left lower leg (tibia and fibula), here are the findings and impression: Findings: * Bones: The tibia and fibula demonstrate normal cortical thickness and trabecular pattern. There is no evidence of acute fracture, dislocation, or significant bone destruction. The proximal tibial ...

**Qwen3-VL (32B)**

**✗ missed bone lesion**

**+ added malalignment**

Radiology Report Patient: [Patient Name/ID] Exam: Radiographs of the Left Lower Leg (Thigh/Lower Leg) Views: Lateral (Image 1), Anteroposterior (AP) (Image 2) Side: Left (L) --- Findings: - Bones: - The left femur, patella, tibia, and fibula are visualized in their entirety from the distal femur to the proximal foot. - There is ...

**Qwen3.6-A3B (35B)**

**✗ missed bone lesion**

Based on the provided radiographic images, here is a draft of the findings and impression for a radiology report. Findings: There are two views of the left lower leg (tibia and fibula). The tibia demonstrates diffuse, coarse trabecular thickening and increased cortical density throughout the diaphysis and metaphysis. This ...

**GLM-5.3-Flash (321B)**

**✓ bone lesion**

**+ added osteopenia**

Radiology Report Examination: Radiographs of the left tibia/fibula, lateral and AP views Findings There is diffuse osteopenia with a coarse, resorptive pattern of the trabeculae involving the tibia and fibula. The proximal tibia demonstrates a mottled, "moth-eaten" appearance with areas of lucency interspersed with patchy ...

**Figure A6. Lower leg case with a permeative osteolytic lesion of the left proximal tibia (biopsy-proven lymphoma).** Reports of Ossa and nine open models. Only Ossa and GLM-5.3-Flash reported the lesion.